\documentclass{article}

\usepackage[T1]{fontenc}
\usepackage{iclr2027_conference,times}

\usepackage{graphicx}
\usepackage{booktabs}
\usepackage{multirow}
\usepackage{amsmath}
\usepackage{amsfonts}
\usepackage{array}
\usepackage{caption}
\usepackage{xcolor}
\usepackage{etoolbox}
\usepackage{microtype}
\usepackage[hyphens]{url}

\usepackage[colorlinks=true,
            linkcolor=red!60!black,
            urlcolor=red!60!black,
            citecolor=blue
           ]{hyperref}
\usepackage{longtable}

\title{MambaSEE: Event-Guided Broad-Range Brightness Restoration}

\author{Mingchao Xu \quad Yunfan Lu\thanks{Corresponding author.} \\
HKUST \\
\texttt{mingchao.xu.casia@gmail.com, luyunfan@ust.hk}
}

\iclrfinalcopy

\begin{document}

\maketitle

\begin{abstract}
Broad-range brightness restoration maps RGB frames captured under low, normal, or high illumination to a target exposure. Events provide complementary measurements when the frames are noisy or saturated.
Balancing global spatial context, temporal information, and reconstruction detail within a compact model remains challenging.
To this end, we present MambaSEE, a compact spatiotemporal architecture that assigns these functions to different operators. 
First, fixed-width additive fusion and attentive state-space modules model each frame--event pair with global context. 
Next, a weight-and-activation 8-bit quantization-aware ConvGRU aggregates three first-in, first-out pairs through backward-then-forward propagation, without observations later than the prediction time.
Finally, a prompt-conditioned depthwise decoder reconstructs fine image details. 
On the SDE and SEE-600K benchmarks, MambaSEE achieves the highest reported average PSNR with the \textbf{lowest FP32-equivalent weight storage} among the compared methods.
On SEE-600K, its PSNR values are 2.01, 1.39, and 5.32 dB higher than the published SEENet results for low-, high-, and normal-light inputs, respectively.
MambaSEE uses mixed-precision weight storage equivalent to \textbf{0.48M} FP32 parameters, about one quarter of SEENet's.
\url{https://github.com/MingChaoXu/MambaSEE}
\end{abstract}

\begin{figure}[h]
\centering
\includegraphics[width=0.99\linewidth]{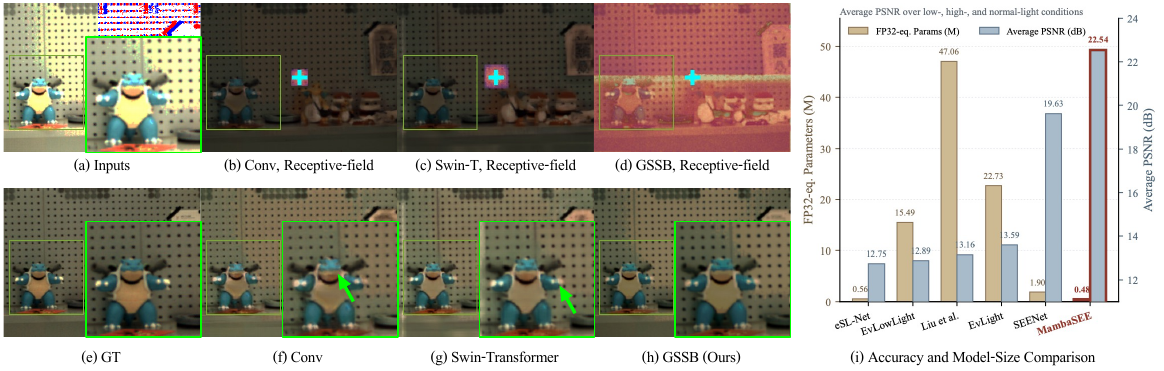}
\caption{From left to right: schematic
receptive-field illustration, qualitative restoration comparison, and
accuracy--model-size comparison. The translucent red regions illustrate
spatial context for the area marked by the green cross, not measured
effective receptive fields. MambaSEE captures broader spatial context and
recovers clearer structural details, whereas previous methods exhibit
ghosting and discontinuities, as indicated by the green arrows. MambaSEE
achieves the highest reported average PSNR with the lowest FP32-equivalent
weight storage among the plotted methods.}
\label{fig:1-CoverFigure}
\end{figure}

\section{Introduction}
Natural illumination spans several orders of magnitude, whereas an RGB camera has a finite exposure and a limited digital range \citep{koshel2012illumination,bernacki2020automatic}.
Underexposure hides weak signals beneath sensor noise, while overexposure clips strong responses.
Both cases destroy texture and contrast, making normal-exposure restoration ill-posed.
Existing frame-based methods address this problem during or after capture.
Automatic exposure selects a global camera setting \citep{bernacki2020automatic}, while exposure correction adjusts captured images \citep{yuan2012automatic}.
Multi-exposure and burst imaging combine observations \citep{mccann2011art,hasinoff2016burst}.
Learning-based methods map degraded images to normal exposure \citep{wei2018deepretinex,zhang2019kind,cai2023retinexformer}.
However, these methods remain limited by frame measurements.
Repeated exposures are sensitive to motion and often cause ghosting \citep{tursun2015state}, while single-frame methods must infer content hidden by noise or lost to saturation.
These limitations have motivated the use of alternative sensing modalities.

Event cameras provide a complementary sensing pathway.
They asynchronously record log-intensity changes with high temporal resolution and a wide dynamic range \citep{gallego2020event}.
As a result, events can preserve motion boundaries and intensity changes when standard frames are degraded.
Their benefits have been shown in low-light enhancement and high-dynamic-range reconstruction \citep{liu2023low,liang2023coherent,liang2024towards,han2020neuromorphic,yang2023learning,cui2024color}.
However, monochrome contrast events do not directly measure absolute intensity or color and provide no signal where intensity is unchanged.
Therefore, event-guided restoration must use sparse intensity changes without allowing event noise to damage the dense image appearance.

EvLight improves image--event fusion through signal-to-noise guidance \citep{liang2024towards}, while EvLowLight and EvLight++ explicitly exploit temporal information \citep{liang2023coherent,chen2024evlight++}.
SEENet \citep{lu2025see} introduced events for broad-range brightness adjustment and presented the large-scale SEE-600K dataset.
It treats events as a brightness dictionary and queries them using image features, enabling a unified solution for low-, normal-, and high-light inputs.
Building on these advances, we focus on retaining global spatial context and a bounded history within a compact, target-exposure-conditioned restoration model.
Simply reducing model capacity may weaken spatial modeling.
Processing additional observations also increases computational demand.
These trade-offs motivate our separation of global spatial modeling, bounded temporal aggregation, and lightweight reconstruction.

Our premise is that a compact model should allocate computation based on the structure of each information source, rather than uniformly shrinking a large fusion backbone. As shown in our framework, MambaSEE separates four functions. First, additive image--event fusion keeps the feature width fixed. Second, Global State-Space Blocks (GSSBs), adapted from MambaIRv2 \citep{guo2025mambairv2}, group semantically related spatial tokens and model global context through a linear-complexity state-space scan. Third, a quantization-aware ConvGRU \citep{ballas2016convgru} aggregates a three-pair FIFO history. Finally, a depthwise convolutional decoder focuses on local detail reconstruction. Spatial modeling is performed before temporal aggregation. Therefore, the temporal module processes frame-wise multimodal features, while the decoder receives both the aggregated feature and the target-exposure prompt.

To predict the image at time $t$, MambaSEE uses a three-pair FIFO window from $t-2$ to $t$. A backward pass supplies time-aligned context to a forward pass, whose newest fused feature feeds the decoder. Each window resets both recurrent states. Our contributions are threefold:
\begin{itemize}
\item \textbf{Lightweight Formulation:}
We introduce a compact decomposition for event-guided brightness restoration that assigns multimodal fusion, global spatial reasoning, temporal aggregation, and local reconstruction to specialized lightweight operators.
Based on this, MambaSEE supports online restoration with 0.48M FP32-equivalent weight storage.
\item \textbf{Efficient Spatiotemporal Framework:} We combine fixed-width additive fusion and full-precision GSSBs with a backward-then-forward INT8 quantization-aware ConvGRU. Time-aligned reverse states condition the forward recurrence within a bounded FIFO history; a prompt-conditioned depthwise decoder reconstructs local details.
\item \textbf{Strong Accuracy-Efficiency Trade-off:}
In these benchmark comparisons, MambaSEE achieves the highest reported average PSNR on SDE~\citep{liang2024towards} and the best reported PSNR, SSIM, and $L_1$ scores across all SEE-600K~\citep{lu2025see} illumination conditions.
\end{itemize}

\section{Related Work}

\noindent\textbf{Frame-Based Methods:}
Frame-based brightness restoration covers both exposure correction across under- and overexposed inputs \citep{afifi2021learning} and low-light enhancement. Retinex-based methods separate reflectance and illumination \citep{wei2018deepretinex,zhang2019kind,wu2022uretinex,cai2023retinexformer}, while other methods learn enhancement curves, direct mappings, or conditional distributions \citep{guo2020zero,xu2022snr,wang2022llflow}. Transformer restoration models enlarge the effective receptive field and capture long-range interactions \citep{liang2021swinir,wang2022uformer,zamir2022restormer,wang2023llformer}. Despite their progress, these methods must infer missing content from the degraded frame alone.

\noindent\textbf{Event-Guided Methods:}
Events support low-light reconstruction, HDR imaging, deblurring, and video restoration. Event-only methods offer high temporal resolution but lack color and absolute intensity \citep{zhang2020learning,rebecq2019high}. Early frame--event fusion demonstrated high-quality image recovery \citep{wang2020event}, while event-guided low-light methods exploit structural and motion cues \citep{liu2023low,liang2023coherent}. EvLight and EvLight++ select reliable features through signal-to-noise guidance \citep{liang2024towards,chen2024evlight++}; recent real-event methods address extreme darkness \citep{wang2024exploring}, and RetinEV and ERetinex use events for illumination and structure recovery \citep{sun2025retinev,guo2025eretinex}. BiEvLight couples event denoising with low-light enhancement through task-aware bi-level learning \citep{yao2026bievlight}. EIC-LIE combines event--illumination collaborative interaction with illumination-aware event filtering \citep{xu2026eiclie}. Events also support multi-bracket and single-exposure HDR restoration across large exposure differences \citep{messikommer2022multi,han2020neuromorphic,yang2023learning,cui2024color,weng2024eventhdr}.
SEE introduced broad-range brightness adjustment and the SEE-600K dataset \citep{lu2025see}, whose prompt-based setting and evaluation protocol are adopted in our work. MambaSEE further targets the accuracy--capacity trade-off and uses preceding observations for online restoration. EvLIR applies a ConvGRU to preserve event-bin order within one exposure interval \citep{zhou2026evlir}, whereas MambaSEE aggregates fused frame--event representations across frame times.

\noindent\textbf{Efficient Global and Temporal Modeling:}
Self-attention provides global interaction but has quadratic complexity in the token count \citep{vaswani2017attention}. Structured state-space models and selective SSMs provide linear-time sequence modeling \citep{gu2022s4,gu2024mamba}; Vision Mamba and VMamba adapt this principle to bidirectional and two-dimensional visual scanning \citep{zhu2024vim,liu2024vmamba}. For restoration, MambaLLIE combines global and local state-space reasoning for low-light enhancement \citep{weng2024mamballie}, MambaIR augments selective scanning with local enhancement and channel attention \citep{guo2024mambair}, and MambaIRv2 groups semantically related tokens in the scan order \citep{guo2025mambairv2}. EVDM further combines events and Mamba for cross-modal fusion and temporal propagation in video deblurring \citep{sun2025evdm}.
Temporal recurrence offers a complementary way to reuse observations across neighboring frames. ConvGRU preserves spatial structure during recurrent aggregation \citep{ballas2016convgru}, while bidirectional recurrent propagation is effective in video restoration \citep{chan2022basicvsrpp}. Efficiency also depends on arithmetic and data movement. Quantization-aware training exposes a network to low-bit weights and activations during optimization \citep{jacob2018quantization,esser2020lsq,shen2021oqat}, and BMTNet explores low precision around the sensitive selective recurrence of Mamba \citep{zhou2025bmtnet}. MambaSEE instead retains full-precision global GSSBs and targets W8A8 QAT at the repeatedly evaluated temporal aggregator.

\section{Method}

\begin{figure*}[t!]
\centering
\includegraphics[width=0.99\textwidth]{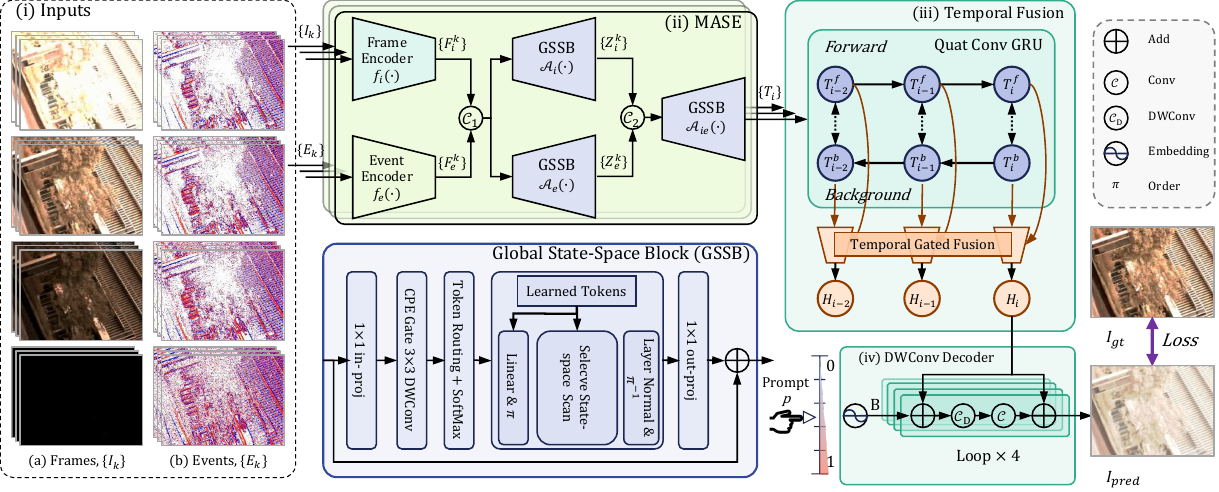}
\caption{\small \textbf{Overview of MambaSEE.} (i) A FIFO sequence of frames and events is
provided as input. (ii) MASE combines additive fusion and GSSBs for global spatial
modeling. (iii) W8A8 ConvGRUs propagate backward then forward, followed by
per-index gated fusion; only $H_i$ feeds (iv) the prompt-conditioned DWConv
decoder. The inset details the GSSB. \(\oplus\), \(\mathcal C\),
\(\mathcal C_D\), and \(\pi\) denote addition, convolution, depthwise
convolution, and token ordering.
For clarity, the diagram omits MASE's signed residual and activation paths (Eq.~\ref{eq:mase}).
}
\label{fig:framework}
\end{figure*} 

\noindent\textbf{Problem Formulation:}
Let $I_k\in\mathbb{R}^{3\times H\times W}$ denote the RGB image captured at
time $k$, and let $E_k\in\mathbb{R}^{B_e\times H\times W}$ be its associated
event slice within the current FIFO input, where $B_e=64$.
We use a FIFO window of
$K=3$ paired observations ending at the latest time $i$. Given a scalar
target-brightness prompt $p$, MambaSEE $f_{see}$ predicts
\begin{equation}
I_{\mathrm{pred}}=f_{see}\!\left(
\{I_k,E_k\}_{k=i-K+1}^{i},p
\right),
\label{eq:problem}
\end{equation}
where $I_{\mathrm{gt}}$ is the normally exposed target at the latest time.
The model never consumes an observation later than $i$.
Following the SEE task protocol \citep{lu2025see}, the target prompt is the global mean of the exposed reference:
\begin{equation}
p=\frac{1}{3HW}\sum_{c=1}^{3}\sum_{y=0}^{H-1}\sum_{x=0}^{W-1}
I_{\mathrm{gt}}(c,y,x).
\label{eq:prompt}
\end{equation}
This prompt descriptor specifies the desired global exposure but provides no spatial structure; consequently, our results assume a known target exposure rather than automatic exposure selection.

\noindent\textbf{Overview:}
Single-image restoration backbones do not directly account for the different
statistics of dense frames and sparse events, nor do they specify how preceding
observations should be reused for online prediction. MambaSEE therefore
separates modality adaptation, global spatial modeling, temporal aggregation,
and reconstruction instead of concatenating every input into one widened
backbone. As shown in Fig.~\ref{fig:framework}, modality-specific heads first
embed each RGB frame and event voxel in a shared feature space. A
parameter-shared Mamba Additive Spatial Encoder (MASE) then performs fixed-width
fusion and frame-wise global modeling, producing $T_k$. Next, a W8A8
quantization-aware FIFO ConvGRU aggregates
$\{T_{i-2},T_{i-1},T_i\}$ into
$H_i$, after which an exposure-conditioned depthwise decoder
reconstructs $I_{\mathrm{pred}}$. Thus, GSSBs model an $HW$-length spatial
sequence per frame, while recurrence operates only on a short history of
already fused features.

\subsection{Mamba Additive Spatial Encoder}

\noindent\textbf{Modality-specific Embedding.}
We first construct a four-channel coordinate map
\begin{equation}
P_0(x,y)=
\begin{bmatrix}
y\bmod2 & x\bmod2 & y/H & x/W
\end{bmatrix}^{\!\top},
\label{eq:coordinate}
\end{equation}
where $x,y$ are zero-based column and row indices, respectively. Two $1\times1$
convolutions transform $P_0$ into a learned positional embedding $P$. The same
$P$ is supplied to both modalities, providing a common spatial reference before
their heterogeneous measurements are fused. For each time $k$, the image and
event heads compute
\begin{equation}
F_{\mathrm{i}}^k=f_{\mathrm{i}}([I_k,P]),
\qquad
F_{\mathrm{e}}^k=f_{\mathrm{e}}([E_k,P]).
\label{eq:heads}
\end{equation}
where $[\cdot,\cdot]$ denotes concatenation. $f_{\mathrm{i}}$ is a
$1\times1$ projection, whereas $f_{\mathrm{e}}$ uses two $1\times1$
convolutions with sigmoid activations to adapt sparse events to the shared
width.
The separate heads prevent the magnitude and sparsity of event voxels from
being treated as if they followed RGB intensity statistics. Meanwhile, the
shared coordinate embedding provides both streams with an identical spatial
reference. Its parity terms identify the local $2\times2$ sampling phase, while
the normalized coordinates disambiguate spatially distant locations before
semantic routing.

\noindent\textbf{Fixed-width Additive Fusion.}
Addition avoids doubling the width of all subsequent global blocks. This is
particularly important because every extra channel would be propagated through
all token projections and state-space blocks. With $3\times3$ convolutions
$\mathcal{C}_1,\mathcal{C}_2$ and H-Swish $\phi$
\citep{howard2019searching}, MASE computes
\begin{align}
F^k&=\mathcal{C}_1(F_{\mathrm{i}}^k+F_{\mathrm{e}}^k),
\qquad \widetilde{F}^k=\phi(F^k), \notag\\
Z_{\mathrm{i}}^k&=\mathcal{A}_{\mathrm{i}}(\widetilde{F}^k),
\qquad
Z_{\mathrm{e}}^k=\mathcal{A}_{\mathrm{e}}(\widetilde{F}^k), \notag\\
Z_{\mathrm{ie}}^k&=
\mathcal{C}_2(Z_{\mathrm{i}}^k+Z_{\mathrm{e}}^k), \notag\\
T_k&=\phi\!\left(
\widetilde{F}^k-\mathcal{A}_{\mathrm{ie}}(Z_{\mathrm{ie}}^k)+F^k
\right).
\label{eq:mase}
\end{align}
Both $\mathcal{A}_{\mathrm{i}}$ and $\mathcal{A}_{\mathrm{e}}$ receive the same fused feature $\widetilde{F}^k$ and differ only in their parameters; their subscripts identify the two parallel branches rather than image-only and event-only inputs. Independent transformations allow them to learn complementary global responses without duplicating the fused representation. The final residual retains low-level appearance, and the same MASE is applied independently to every pair before temporal fusion.

\subsection{Global State-Space Modeling}

Each $\mathcal{A}$ is a full-precision Global State-Space Block (GSSB)
inspired by the Attentive State-Space Module of MambaIRv2
\citep{guo2025mambairv2}. Given $U\in\mathbb{R}^{L\times C}$ with $L=HW$, a
hard Gumbel-Softmax router \citep{jang2017categorical} assigns visual tokens to
learned semantic tokens and produces a state prompt $\rho$. The induced
permutation $\pi$ places semantically related locations nearby along the
reordered sequence before selective scanning:
\begin{equation}
\begin{aligned}
U_\pi&=\operatorname{Sort}_{\pi}(\Psi(U)),\\
V_\pi&=\mathcal{W}_{o}\operatorname{LN}[
\operatorname{SSM}(U_\pi;\rho)],\\
\mathcal{A}(U)&=U+\operatorname{Unsort}_{\pi}(V_\pi),
\end{aligned}
\label{eq:gssb}
\end{equation}
where $\Psi$ denotes the input projection and conditional positional gate,
while $\mathcal{W}_{o}$ is the output projection. The inverse permutation
restores the image layout. Reordering allows distant regions with similar
appearance or exposure to exchange information along the selective scan, while
the scan remains linear in the number of spatial tokens. For the $l$-th
reordered token $u_l=(U_\pi)_l$, the prompted selective state-space recurrence
is written as
\begin{equation}
\begin{aligned}
h_l&=\bar{A}_l h_{l-1}+\bar{B}_l u_l,\\
o_l&=(c_l+\rho_l)^\top h_l+D_{\mathrm{ssm}}u_l ,
\end{aligned}
\label{eq:ssm}
\end{equation}
where $h_l$ and $o_l$ denote the selective state and output feature,
respectively. The input-dependent $\bar{A}_l$ and $\bar{B}_l$ are the
discretized state-transition and input parameters, while $c_l$ is the readout
vector. The routing-derived prompt $\rho_l$ modulates the state readout, and
$D_{\mathrm{ssm}}$ denotes the learned direct feed-through parameter. The state
therefore propagates global context without forming the dense pairwise affinity
matrix required by self-attention.
Unlike the single-image pipeline of MambaIRv2~\citep{guo2025mambairv2}, MambaSEE places each GSSB after
fixed-width image--event fusion and before temporal aggregation. Spatial scans
therefore remain $HW$ long, while the compact recurrent module handles history
instead of extending the state-space sequence to $KHW$ tokens. The novelty is
thus the task-specific organization of global state-space reasoning with sparse
events and bounded temporal evidence, rather than the attentive operator alone.

\subsection{Quantized FIFO Temporal Aggregation}
\noindent\textbf{FIFO Feature Fusion.}
MASE produces $\{T_{i-2},T_{i-1},T_i\}$, pooled to
$X_k=\operatorname{AvgPool}_2(T_k)$. A reverse ConvGRU
\citep{ballas2016convgru} first traverses the window from $i$ to $i-2$.
Its aligned state $T_k^b$ conditions the forward input
$\widetilde X_k=X_k+\mathcal P_b(T_k^b)$ through a learned W8A8
$1\times1$ projection. The forward ConvGRU then traverses $i-2$ to $i$.
Upsampled states are fused with the full-resolution feature:
\begin{align}
\Gamma_k&=[T_k,\operatorname{Up}(T_k^f),
\operatorname{Up}(T_k^b)], \notag\\
g_k&=G(\Gamma_k),\qquad \Delta_k=D(\Gamma_k), \notag\\
H_k&=T_k+g_k\odot\Delta_k.
\label{eq:temporal}
\end{align}
The last convolution of the delta branch $D$ is zero-initialized, so temporal
fusion begins as an identity update.

Only $H_i$ is decoded for the reported prediction. Although $T_i^b$ starts
from the current feature and zero state, every reverse state also enters
the forward recurrence and can affect $T_i^f$. Both passes reset each
window; no input later than $i$ is used. Appendix~\ref{sec:implementation_spec}
gives the recurrences and counting scope. Accuracy uses full-window
recomputation; the conditional cost estimate assumes cached MASE features.
Weights are shared across time, and $K=3$ bounds recurrent work.

\noindent\textbf{Quantization-aware Temporal Computation.}
We expose the temporal convolutions to INT8 discretization during training
\citep{jacob2018quantization,esser2020lsq,shen2021oqat}. For tensor $x$ with
scale $s$, signed uniform fake quantization is
\begin{equation}
\begin{aligned}
q(x;s)&=\operatorname{clip}
\big(\operatorname{round}(x/s),-128,127\big),\\
Q(x;s)&=s\cdot q(x;s).
\end{aligned}
\label{eq:int8}
\end{equation}
Weights use per-output-channel scales, activations use per-tensor scales, and a
straight-through estimator handles the non-differentiable rounding operation.
Fake quantization retains floating-point tensors during training while
simulating the values representable by the deployment quantizer. W8A8
simulation covers the ConvGRUs, $\mathcal P_b$, and the convolutions in $G$ and $D$;
nonlinearities, interpolation, hidden states, GSSBs, and the decoder remain
floating point. We therefore report bit-width-aware arithmetic estimates but
make no measured latency or energy claim without an exported integer backend on target hardware.

\subsection{Exposure-Conditioned Lightweight Reconstruction}

The decoder expands $p$ into a constant map and uses two $1\times1$ convolutions to produce the exposure embedding $B$ shown in Fig.~\ref{fig:framework}. 
Its input feature is initialized as $R_0=\mathcal{C}_{\mathrm{in}}(H_i+B)$, and the same embedding is injected in every residual block.
The decoder contains four residual groups with two blocks per group. Given feature $R_l$, a block computes
\begin{equation}
\begin{aligned}
\widetilde{R}_l
&=\mathcal{C}_{D}^{l}\big(\operatorname{GN}(R_l+B)\big),\\
R_{l+1}
&=R_l+\mathcal{C}_{\mathrm{pw},2}^{l}\big(
\phi(\mathcal{C}_{\mathrm{pw},1}^{l}(\widetilde{R}_l))\big),
\end{aligned}
\label{eq:decoderblock}
\end{equation}
where $\mathcal{C}_{D}$ is a $5\times5$ depthwise convolution
\citep{chollet2017xception}, GN is group normalization
\citep{wu2018group}, and the pointwise convolutions expand then restore the
channel width. Depthwise filtering enlarges the local receptive field without
the parameter cost of a dense spatial convolution, while group normalization
does not rely on large-batch statistics. Four two-block residual groups use
dilation rates 1 and 2. Repeatedly injecting $B$ keeps the requested exposure
available throughout reconstruction rather than only at the decoder input. A
depthwise global tail, GELU \citep{hendrycks2016gelu}, and a $3\times3$
convolution produce $I_{\mathrm{pred}}$.

\noindent\textbf{Loss Function:}
We optimize a Charbonnier reconstruction term \citep{lai2018fast} and a
gradient-magnitude term. Let $N=3HW$,
$\epsilon_n=I_{\mathrm{pred},n}-I_{\mathrm{gt},n}$, and
$\delta_d=|\nabla_dI_{\mathrm{pred}}|
-|\nabla_dI_{\mathrm{gt}}|$. The loss function is
\begin{align}
\mathcal{L}
&=\frac{1}{N}\sum_{n=1}^{N}\sqrt{\epsilon_n^2+10^{-6}}+
\sum_{d\in\{x,y\}}\|\delta_d\|_{1,\mathrm{mean}}.
\label{eq:total}
\end{align}
The robust Charbonnier penalty limits the influence of large pixel residuals,
whereas the gradient term discourages over-smoothed edges;
$\|\cdot\|_{1,\mathrm{mean}}$ denotes the mean absolute value.
Temporal evidence is learned in feature space.

\section{Experiments}

\begin{table*}[t]
    \centering
    \scriptsize
    \setlength{\tabcolsep}{1.6pt}
    \renewcommand{\arraystretch}{1.1}
    \begin{tabular*}{\textwidth}{@{\extracolsep{\fill}} l|ccc ccc ccc|ccc}
        \toprule
        \multirow{2}{*}{\textbf{Method}}
        & \multicolumn{3}{c}{\textbf{Low Light}}
        & \multicolumn{3}{c}{\textbf{High Light}}
        & \multicolumn{3}{c}{\textbf{Normal Light}}
        & \multicolumn{3}{c}{\textbf{Average}} \\
        \cmidrule(lr){2-4}
        \cmidrule(lr){5-7}
        \cmidrule(lr){8-10}
        \cmidrule(lr){11-13}
        & PSNR $\uparrow$ & SSIM $\uparrow$ & $L_1$ $\downarrow$
        & PSNR $\uparrow$ & SSIM $\uparrow$ & $L_1$ $\downarrow$
        & PSNR $\uparrow$ & SSIM $\uparrow$ & $L_1$ $\downarrow$
        & PSNR $\uparrow$ & SSIM $\uparrow$ & $L_1$ $\downarrow$ \\
        \midrule

        eSL-Net
        & 11.95 & 0.3845 & 0.2421
        & 12.84 & 0.4660 & 0.2076
        & 13.45 & 0.5682 & 0.1957
        & 12.75 & 0.4729 & 0.2151 \\

        EvLowLight
        & 12.83 & 0.4511 & 0.2151
        & 12.79 & 0.4696 & 0.2084
        & 13.04 & 0.5531 & 0.2144
        & 12.89 & 0.4913 & 0.2126 \\

        Liu et al.
        & 13.48 & 0.5068 & 0.1946
        & 12.30 & 0.4766 & 0.2221
        & 13.70 & 0.5474 & 0.2151
        & 13.16 & 0.5103 & 0.2106 \\

        EvLight
        & 13.70 & 0.5150 & 0.1960
        & 13.45 & 0.4918 & 0.1990
        & 13.63 & 0.5924 & 0.2004
        & 13.59 & 0.5331 & 0.1985 \\

        SEENet
        & \underline{18.77} & \underline{0.6303} & \underline{0.0971}
        & \underline{19.21} & \underline{0.6675} & \underline{0.0806}
        & \underline{20.92} & \underline{0.8002} & \underline{0.0606}
        & \underline{19.63} & \underline{0.6993} & \underline{0.0794} \\

        \midrule

        \textbf{MambaSEE (Ours)}
        & \textbf{20.78} & \textbf{0.6961} & \textbf{0.0794}
        & \textbf{20.60} & \textbf{0.6981} & \textbf{0.0701}
        & \textbf{26.24} & \textbf{0.8761} & \textbf{0.0338}
        & \textbf{22.54} & \textbf{0.7568} & \textbf{0.0611} \\

        \bottomrule
    \end{tabular*}
    \caption{Benchmark comparison on SEE-600K. Baselines use the SEE-trained
    results of \citet{lu2025see}; see Appendix~\ref{sec:baseline_protocol} for
    sources and input conditions. Average equally weights the three
    illumination conditions. Best and second-best reported scores are
    \textbf{bold} and \underline{underlined}, respectively.}
    \label{tab:results_different_lighting}
\end{table*}

\noindent\textbf{Experimental Setup:}
\textit{\textbf{Datasets:}}
We evaluate MambaSEE on SDE \citep{liang2024towards} and SEE-600K
\citep{lu2025see}. SDE evaluates indoor and outdoor low-light enhancement,
whereas SEE-600K covers low-, high-, and normal-light inputs.
We use the official scene-level split of SEE-600K and the sequence-level split
of SDE. Following the target-conditioned formulation of SEE~\citep{lu2025see},
MambaSEE receives the reference-derived target-brightness prompt in
Eq.~\ref{eq:prompt} on both datasets. Each FIFO input contains three causal RGB
frames ending at the prediction time and a 192-channel event tensor
partitioned into three consecutive 64-channel slices.
\noindent\textit{\textbf{Evaluation metrics:}}
We report PSNR and SSIM \citep{wang2004image} on both datasets and the
protocol-specific $L_1$ error on SEE-600K; higher PSNR/SSIM and lower $L_1$
are better.
\noindent\textit{\textbf{Complexity metrics:}}
Table~\ref{tab:quantitative_comparison} reports operation-count estimates and FP32-equivalent
weight storage. For MambaSEE, following EMQ \citep{dong2023emq} and USDN
\citep{jeon2024usdn}, we compute
\begin{equation}
P_{\mathrm{eq32}}
=\sum_l N_l\frac{b_l^w}{32},
\qquad
\operatorname{BOPs}
=\sum_l F_l b_l^w b_l^a.
\label{eq:complexity}
\end{equation}
where $N_l$, $F_l$, $b_l^w$, and $b_l^a$ denote weight count, operation count, and
assigned weight/activation bit-widths. MambaSEE has $0.73M$ trainable parameters,
including $0.32M$ W8 temporal weights, yielding $0.48M$ FP32-equivalent storage.
Under steady-state feature reuse, the conditional estimate counts one new
spatial pair, both complete recurrent passes, the inter-pass projections
$\mathcal P_b$, all gated updates, and one decode. At $256\times256$, the
reported estimate is $45.19G$ MACs. Within this scope, temporal W8A8 reduces
nominal BOPs by 41.53\% relative to all-FP32.
\begin{table*}[t]
    \centering
    \scriptsize
    \setlength{\tabcolsep}{2pt}
    \renewcommand{\arraystretch}{1.08}
    \begin{tabular*}{\textwidth}{@{\extracolsep{\fill}} lrrccc cc cc cc}
        \toprule
        \multirow{2}{*}{\textbf{Method}}
        & \multirow{2}{*}{\shortstack{\textbf{FLOPs}\\\textbf{(G)}}}
        & \multirow{2}{*}{\shortstack{\textbf{Eq. Storage}\\\textbf{(M)}}}
        & \multirow{2}{*}{\textbf{Events}}
        & \multirow{2}{*}{\textbf{Temporal}}
        & \multirow{2}{*}{\shortstack{\textbf{Brightness}\\\textbf{Prompt}}}
        & \multicolumn{2}{c}{\textbf{Indoor}}
        & \multicolumn{2}{c}{\textbf{Outdoor}}
        & \multicolumn{2}{c}{\textbf{Average}} \\
        \cmidrule(lr){7-8}
        \cmidrule(lr){9-10}
        \cmidrule(lr){11-12}
        & & & & & & PSNR $\uparrow$ & SSIM $\uparrow$
                & PSNR $\uparrow$ & SSIM $\uparrow$
                & PSNR $\uparrow$ & SSIM $\uparrow$ \\
        \midrule

        SNR
        & 26.35  & 4.01  & $\times$
        & $\times$ & $\times$
        & 20.05  & 0.6302 & 22.18 & 0.6611 & 21.12 & 0.6457 \\

        UFormer
        & \textbf{12.00}  & 5.29  & $\times$
        & $\times$ & $\times$
        & 21.09  & 0.7524 & 22.32 & 0.7469 & 21.71 & 0.7497 \\

        LLFlow
        & 409.50 & 39.91 & $\times$
        & $\times$ & $\times$
        & 20.92  & 0.6610 & 21.68 & 0.6467 & 21.30 & 0.6539 \\

        Retinexformer
        & 15.57  & 1.61  & $\times$
        & $\times$ & $\times$
        & 21.30  & 0.6920 & 22.92 & 0.6834 & 22.11 & 0.6877 \\

        \midrule

        E2VID+
        & 27.99  & 10.71 & $\checkmark$
        & $\checkmark$ & $\times$
        & 15.19  & 0.5891 & 15.01 & 0.5765 & 15.10 & 0.5828 \\

        ELIE
        & 440.32 & 33.36 & $\checkmark$
        & $\times$ & $\times$
        & 19.98  & 0.6168 & 20.69 & 0.6533 & 20.34 & 0.6350 \\

        HDRev
        & 118.65 & 13.42 & $\checkmark$
        & $\checkmark$ & $\times$
        & 21.13  & 0.6239 & 21.82 & 0.6824 & 21.47 & 0.6531 \\

        Wang et al.
        & 170.32 & 7.38  & $\checkmark$
        & $\times$ & $\times$
        & 21.29  & 0.6786 & 22.08 & 0.7052 & 21.68 & 0.6919 \\

        eSL-Net
        & 560.94 & 0.56  & $\checkmark$
        & $\times$ & $\times$
        & 21.25  & 0.7277 & 22.42 & 0.7187 & 21.84 & 0.7232 \\

        Liu et al.
        & 44.71  & 47.06 & $\checkmark$
        & $\times$ & $\times$
        & 21.79  & 0.7051 & 23.35 & 0.6895 & 22.57 & 0.6973 \\

        EvLowlight
        & 524.95 & 15.49 & $\checkmark$
        & $\checkmark$ & $\times$
        & 20.57  & 0.6217 & 20.04 & 0.6485 & 20.31 & 0.6351 \\

        EvLight
        & 180.90 & 22.73 & $\checkmark$
        & $\times$ & $\times$
        & 22.44  & 0.7697
        & 23.21  & 0.7505
        & 22.83  & 0.7601 \\

        BiEvLight & 61.59 & 2.471 & $\checkmark$
        & $\times$ & $\times$
        & 22.87 & 0.7750 & 24.36 & 0.7451 & 23.61 & 0.7601 \\

        SEENet
        & 405.72 & 1.90  & $\checkmark$
        & $\times$ & $\checkmark$
        & 22.54 & 0.7756
        & \underline{24.60} & 0.7692
        & 23.57 & 0.7724 \\

        EvLight++
        & 225.91 & 26.21  & $\checkmark$
        & $\checkmark$ & $\times$
        & 22.67 & \underline{0.7791}
        & 23.34 & 0.7676
        & 23.01 & 0.7733 \\

        EIC-LIE & 70.95 & 2.13 & $\checkmark$
        & $\times$ & $\times$
        & \underline{23.33} & 0.7573 & 24.22 & \textbf{0.8200} & \underline{23.78} & \textbf{0.7887} \\

        \midrule

        \textbf{MambaSEE (Ours)}
        & 45.19$^\dagger$ & 0.48 & $\checkmark$
        & $\checkmark$ & $\checkmark$
        & \textbf{25.01} & \textbf{0.7883}
        & \textbf{26.40} & \underline{0.7798}
        & \textbf{25.71} & \underline{0.7841} \\

        \bottomrule
    \end{tabular*}
    \caption{SDE benchmark comparison. Sources and input
    settings are documented in Appendix~\ref{sec:baseline_protocol}.
    Average equally weights Indoor and
    Outdoor; bold/underlined values mark the highest/second-highest
    reported scores. $^\dagger$MambaSEE counts one operation per MAC under
    cached steady-state feature reuse.
    Baseline FLOPs retain their source conventions.
    Storage is theoretical FP32-equivalent weight storage, assuming FP32
    weights for baselines and the stated mixed precision for MambaSEE.}
    \label{tab:quantitative_comparison}
\end{table*}

\noindent\textbf{Implementation Details:}
The model uses 64-channel features, GSSBs with state dimension 16, semantic
rank 32, and 64 tokens, and a 48-channel FIFO ConvGRU. We configure training
schedules of 20 epochs on SEE-600K and 40 epochs on SDE, using AdamW
\citep{loshchilov2019decoupled} with respective initial learning rates of
$2\times10^{-4}$ and $4\times10^{-4}$. Both settings use weight decay $10^{-2}$, cosine
annealing \citep{loshchilov2017sgdr}, and batch size 2. We use
$128\times256$ crops on SEE-600K and $256\times256$ crops on SDE.
Mixed-precision training \citep{micikevicius2018mixed} is enabled, the random
seed is 9527, and the loss follows Eq.~\ref{eq:total}. These settings are shared
across the corresponding ablation variants unless otherwise stated.

\noindent\textbf{Compared Methods and Protocol:}
Following SEE's task formulation \citep{lu2025see}, we evaluate broad-range
restoration on SEE-600K and low-light enhancement on SDE. Baseline results are
quoted from SEE Table~2 (SDE) and the SEE-trained block of Table~3 (SEE-600K),
with EvLight++ from Tables~2 and~7 of \citet{chen2024evlight++},
and BiEvLight and EIC-LIE from \citet{yao2026bievlight} and \citet{xu2026eiclie}.
These are complete-method comparisons with model-specific inputs and
conditioning, including MambaSEE's three-pair history and reference-derived
exposure prompt. Sources and reporting conventions appear in
Appendix~\ref{sec:baseline_protocol}; our inference and scoring procedures
are specified in Appendix~\ref{sec:implementation_spec}.

\noindent\textbf{Comparison on SDE:}
Against the published SDE results in Table~\ref{tab:quantitative_comparison},
MambaSEE has the highest tabulated average PSNR ($25.71 dB$), exceeding
EIC-LIE by $1.93 dB$, BiEvLight by $2.10 dB$, SEENet by
$2.14 dB$ and Retinexformer, the highest-PSNR frame-only baseline, by
$3.60 dB$.
Its average SSIM is 0.7841 versus
0.7724 for SEENet, with 74.7\% lower FP32-equivalent storage ($0.48M$ versus
$1.90M$).
Under the conditional streaming accounting, temporal W8A8 reduces
nominal BOPs by 41.53\% versus all-FP32. Cross-method BOPs are unavailable
without the baselines' layer-wise precision.

\noindent\textbf{Comparison on SEE-600K:}
Among the published SEE-trained benchmark results in
Table~\ref{tab:results_different_lighting}, MambaSEE achieves the best reported
PSNR, SSIM, and $L_1$ under all three illumination conditions. Relative to
SEENet, PSNR gains are 2.01, 1.39, and 5.32 dB for low-, high-, and
normal-light inputs, respectively. Improvements span both exposure extremes,
with the largest PSNR margin under normal light.

\begin{figure*}
\centering
\includegraphics[width=0.95\textwidth]{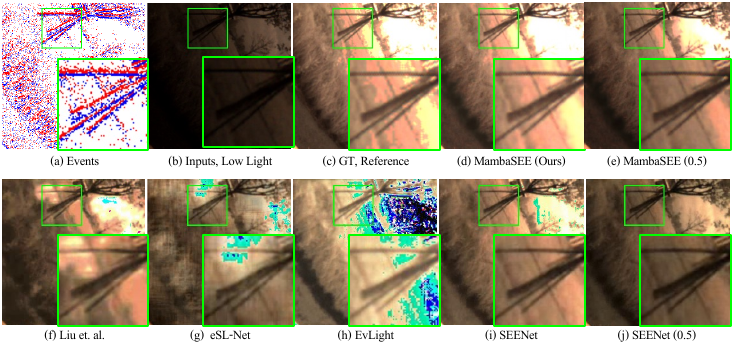}
\caption{\small Comparison on SEE; ``(0.5)'' denotes a brightness prompt of $p=0.5$.}
\label{fig:comparison}
\end{figure*}

\subsection{Ablation Studies}
\label{sec:ablation_studies}

\begin{table}[!htbp]
    \centering
    \scriptsize
    \setlength{\tabcolsep}{1.4pt}
    \renewcommand{\arraystretch}{1.08}
    \begin{tabular*}{\textwidth}{@{\extracolsep{\fill}} c|l l l r|ccc ccc ccc}
        \toprule
        \multirow{2}{*}{\textbf{Case}}
        & \multirow{2}{*}{\textbf{Spatial Block}}
        & \multirow{2}{*}{\textbf{Decoder}}
        & \multirow{2}{*}{\textbf{Temporal}}
        & \multirow{2}{*}{\shortstack{\textbf{Eq. Storage}\\\textbf{(M)}}}
        & \multicolumn{3}{c}{\textbf{Low Light}}
        & \multicolumn{3}{c}{\textbf{High Light}}
        & \multicolumn{3}{c}{\textbf{Normal Light}} \\
        \cmidrule(lr){6-8}\cmidrule(lr){9-11}\cmidrule(lr){12-14}
        & & & &
        & PSNR $\uparrow$ & SSIM $\uparrow$ & $L_1$ $\downarrow$
        & PSNR $\uparrow$ & SSIM $\uparrow$ & $L_1$ $\downarrow$
        & PSNR $\uparrow$ & SSIM $\uparrow$ & $L_1$ $\downarrow$ \\
        \midrule
        1 & Swin & R1 & -- & 0.93
        & 16.37 & 0.5971 & 0.1288
        & 17.02 & 0.6044 & 0.1111
        & 18.03 & 0.7212 & 0.1030 \\
        2 & GSSB & R1 & -- & 0.21
        & 19.35 & 0.6394 & 0.0969
        & 20.40 & 0.6778 & 0.0733
        & 25.29 & 0.8552 & 0.0391 \\
        3 & GSSB & DWConv & -- & 0.40
        & 19.98 & 0.6650 & 0.0885
        & 20.55 & 0.6952 & 0.0711
        & 26.23 & 0.8736 & 0.0343 \\
        4 & GSSB & DWConv & FP32 GRU & 0.73
        & 20.69 & 0.6922 & 0.0806
        & \textbf{20.67} & 0.6975 & \textbf{0.0697}
        & \textbf{26.40} & \textbf{0.8771} & \textbf{0.0334} \\
        5 & GSSB & DWConv & W8A8 GRU & 0.48
        & \textbf{20.78} & \textbf{0.6961} & \textbf{0.0794}
        & 20.60 & \textbf{0.6981} & 0.0701
        & 26.24 & 0.8761 & 0.0338 \\
        \bottomrule
    \end{tabular*}
    \caption{Progressive module-level ablation on SEE-600K. R1 is the original
    SEENet decoder~\citep{lu2025see}, and DWConv is our depthwise-convolutional
    decoder. ``--'' disables temporal aggregation.
    Cases 4 and 5 use the same architecture, with the selected
    GRU layers in FP32 and W8A8, respectively. Case 5 is MambaSEE in
    Table~\ref{tab:results_different_lighting}. Eq. Storage denotes theoretical
    FP32-equivalent weight storage (parameter count for FP32 Cases 1--4).
    Bold marks the best result in each column.}
    \label{tab:ablation}
\end{table}

\begin{figure}[!t]
\centering
\includegraphics[width=\linewidth]{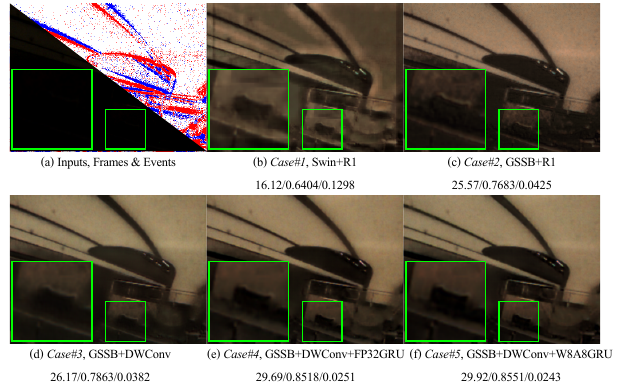}
\caption{\small Qualitative comparison of the configurations in Table~\ref{tab:ablation}. Green boxes indicate matched regions and their $2\times$ zoomed views. Values denote PSNR/SSIM/($L_1$).
}
\label{fig:placeholder}
\end{figure}

Table~\ref{tab:ablation} presents a progressive module-level ablation on
SEE-600K. Each step evaluates a module replacement or addition in the current
configuration, rather than isolating the effects of individual mechanisms.
Fig.~\ref{fig:placeholder} illustrates the corresponding restoration results.

\noindent\textbf{Spatial-block replacement:}
Replacing Swin with the full-precision GSSB while retaining the R1 decoder
(Case 2) increases average PSNR and SSIM by 4.54 dB and 0.0832 and reduces
$L_1$ by 0.0445. PSNR gains are 2.98, 3.38, and 7.26 dB under low, high,
and normal light, respectively, with all three metrics improving in every
condition. This is the largest observed increment along the tested sequence;
the benefit of the GSSB replacement extends beyond low-light enhancement.

\noindent\textbf{Decoder replacement:}
Replacing R1 with the proposed depthwise decoder (Case 3) improves average
PSNR and SSIM by 0.57 dB and 0.0205 and reduces $L_1$ by 0.0051. All three
metrics improve under each lighting condition, with the largest PSNR gain
of 0.94 dB under normal light. Thus, within the GSSB-based configuration,
the lightweight decoder improves reconstruction without sacrificing one
illumination regime for another.

\noindent\textbf{FIFO temporal module:}
Adding the FP32 FIFO ConvGRU (Case 4) improves average PSNR by 0.33 dB.
The largest gain occurs in low light: PSNR rises by 0.71 dB, SSIM by
0.0272, and $L_1$ falls by 0.0079. High- and normal-light PSNR improve by
0.12 and 0.17 dB, respectively. The stronger low-light improvement is
consistent with the motivation to supplement less reliable frame cues
through temporal processing.

\noindent\textbf{Quantized serial temporal model:}
The final W8A8 model (Case 5) reaches 22.54 dB, 0.7568 SSIM, and 0.0611
$L_1$. Relative to the FP32 reference, average PSNR differs by $-0.05$ dB,
SSIM by $+0.0012$, and $L_1$ by $-0.0001$; PSNR differences are $+0.09$,
$-0.07$, and $-0.16$ dB under low, high, and normal light. These small
differences leave the reported frame-level quality close to FP32, with lower
FP32-equivalent weight storage and nominal BOPs under the stated accounting.

\begingroup

\begin{table*}[t]
    \centering
    \scriptsize
    \setlength{\tabcolsep}{1.4pt}
    \renewcommand{\arraystretch}{1.08}
    \begin{tabular*}{\textwidth}{@{\extracolsep{\fill}} c|l l l|ccc ccc ccc}
        \toprule
        \multirow{2}{*}{\textbf{Case}}
        & \multicolumn{3}{c|}{\textbf{Configuration}}
        & \multicolumn{3}{c}{\textbf{Low Light}}
        & \multicolumn{3}{c}{\textbf{High Light}}
        & \multicolumn{3}{c}{\textbf{Normal Light}} \\
        \cmidrule(lr){2-4}\cmidrule(lr){5-7}\cmidrule(lr){8-10}\cmidrule(lr){11-13}
        & \textbf{Window} & \textbf{Temporal} & \textbf{Input}
        & PSNR $\uparrow$ & SSIM $\uparrow$ & $L_1$ $\downarrow$
        & PSNR $\uparrow$ & SSIM $\uparrow$ & $L_1$ $\downarrow$
        & PSNR $\uparrow$ & SSIM $\uparrow$ & $L_1$ $\downarrow$ \\
        \midrule
        1 & K1 & BI & Original
        & 20.43 & 0.6778 & 0.0824 & 20.61 & 0.6955 & 0.0704 & 26.20 & 0.8738 & 0.0343 \\
        2$^\dagger$ & K3 & BI & Original
        & 20.78 & 0.6961 & 0.0794 & 20.60 & 0.6981 & 0.0701 & 26.24 & 0.8761 & 0.0338 \\
        3 & K5 & BI & Original
        & 20.94 & 0.7070 & 0.0769 & 20.80 & 0.6982 & 0.0686 & 26.24 & 0.8751 & 0.0340 \\
        4 & K3 & Forward & Original
        & 20.49 & 0.6881 & 0.0831 & 20.49 & 0.6880 & 0.0732 & 26.34 & 0.8741 & 0.0337 \\
        5 & K3 & BI & Zero events
        & 19.86 & 0.6443 & 0.0913 & 20.71 & 0.6973 & 0.0691 & 26.24 & 0.8740 & 0.0341 \\
        6 & K3 & BI & Repeat current
        & 20.37 & 0.6757 & 0.0833 & 20.56 & 0.6949 & 0.0706 & 26.22 & 0.8728 & 0.0341 \\
        \bottomrule
    \end{tabular*}
    \caption{SEE-600K input and temporal controls. BI is causal
    backward-then-forward propagation. ``Repeat current'' repeats RGB and
    its K1-window events in all slots during training and evaluation.
    $^\dagger$Case 2 (MambaSEE) uses the benchmark reference in Table~\ref{tab:ablation}.}
    \label{tab:temporal_event_ablation}
\end{table*}

\begin{figure}[!htbp]
\centering
\includegraphics[width=0.90\linewidth]{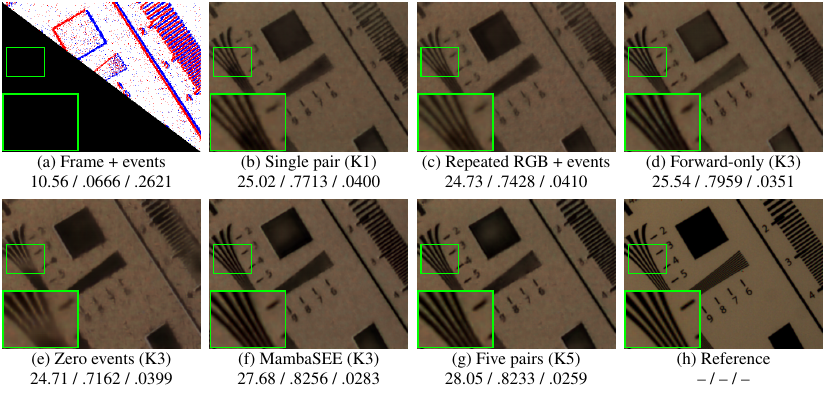}
\caption{\small Temporal and event controls on a low-light SEE-600K resolution
chart. Panel (a) diagonally combines the current RGB frame and its K1-window
events. Green boxes show matched regions and $2\times$ enlargements.
Values denote full-image PSNR/SSIM/($L_1$);
panel (a) scores refer to the RGB input.}
\label{fig:temporal_event_visual}
\end{figure}

\noindent\textbf{Window length and historical observations.}
Table~\ref{tab:temporal_event_ablation} compares K1/K3/K5, with low-light
PSNR of 20.43/20.78/20.94 dB; K1 retains the temporal module.
Longer windows provide more temporal information, with the clearest
accuracy gains under low light.
Case 6 repeats current RGB and K1-window events across K3 slots in
training and evaluation. Distinct history raises the three-condition
mean PSNR from 22.38 to 22.54 dB.
This supports exploiting distinct temporal observations rather than
merely repeating the current input.

\noindent\textbf{Propagation direction.}
Compared with forward-only processing at K3, backward-then-forward propagation improves mean PSNR/SSIM
from 22.44/0.7501 to 22.54/0.7568. Low-/high-light PSNR gains are
0.29/0.11 dB, but normal-light PSNR is 0.10 dB lower.
Overall, this provides a modest accuracy improvement over forward-only processing.

\noindent\textbf{Event information.}
The retrained zero-event K3 (Case 5) retains RGB history and brightness
conditioning, reaching 22.27 dB mean PSNR. Events raise low-light PSNR from
19.86 to 20.78 dB and SSIM from 0.6443 to 0.6961.
Event information is important, especially under low light, while our
architecture itself provides effective restoration even without events.

\endgroup

\section{Conclusion}
MambaSEE addresses event-guided broad-range brightness restoration through
a compact division of spatial modeling, temporal aggregation, and image
reconstruction. Fixed-width additive fusion and full-precision GSSBs capture
global context, while an INT8 quantization-aware FIFO ConvGRU aggregates
historical features and an exposure-conditioned depthwise decoder recovers
local details. With 0.48M FP32-equivalent weight storage, MambaSEE achieves
the highest reported average PSNR on SDE and the best reported PSNR, SSIM,
and $L_1$ across SEE-600K illumination conditions among the compared methods.
These results demonstrate a favorable accuracy--storage trade-off for
event-guided restoration across diverse illumination conditions.

\clearpage
\subsection*{AI use statement}
Generative AI tools assisted with language editing and \LaTeX{} formatting.
The authors reviewed and verified all AI-assisted material and take
responsibility for the final text, claims, and artifacts in this work.

\subsection*{Reproducibility statement}
The experimental setup in the main paper specifies the datasets, official
splits, evaluation metrics, model configuration, optimization settings, random
seed, and complexity accounting used in our experiments. The supplementary
material provides additional dataset, preprocessing, input-construction, and
notation details. Appendix~\ref{sec:baseline_protocol} documents the numerical
sources and protocol boundaries of the quoted baseline comparisons.
Appendix~\ref{sec:implementation_spec} specifies the temporal and decoder
paths, quantizer scale computation, routing behavior, image evaluation
settings, and the boundary of the cached complexity estimates.

\bibliography{ref}

@book{koshel2012illumination,
  title={Illumination Engineering: design with nonimaging optics},
  author={Koshel, R John},
  year={2012},
  publisher={John Wiley \& Sons}
}

@article{bernacki2020automatic,
  title={Automatic exposure algorithms for digital photography},
  author={Bernacki, Jaros{\l}aw},
  journal={Multimedia Tools and Applications},
  volume={79},
  number={19--20},
  pages={12751--12776},
  year={2020},
  publisher={Springer}
}

@inproceedings{yuan2012automatic,
  title={Automatic exposure correction of consumer photographs},
  author={Yuan, Lu and Sun, Jian},
  booktitle={Computer Vision--ECCV 2012: 12th European Conference on Computer Vision, Florence, Italy, October 7-13, 2012, Proceedings, Part IV 12},
  pages={771--785},
  year={2012},
  organization={Springer}
}

@book{mccann2011art,
  title={The art and science of HDR imaging},
  author={McCann, John J and Rizzi, Alessandro},
  year={2011},
  publisher={John Wiley \& Sons}
}

@article{hasinoff2016burst,
  title={Burst photography for high dynamic range and low-light imaging on mobile cameras},
  author={Hasinoff, Samuel W and Sharlet, Dillon and Geiss, Ryan and Adams, Andrew and Barron, Jonathan T and Kainz, Florian and Chen, Jiawen and Levoy, Marc},
  journal={ACM Transactions on Graphics},
  volume={35},
  number={6},
  pages={1--12},
  year={2016},
  publisher={ACM New York, NY, USA}
}

@article{gallego2020event,
  title={Event-based vision: A survey},
  author={Gallego, Guillermo and Delbr{\"u}ck, Tobi and Orchard, Garrick and Bartolozzi, Chiara and Taba, Brian and Censi, Andrea and Leutenegger, Stefan and Davison, Andrew J and Conradt, J{\"o}rg and Daniilidis, Kostas and others},
  journal={IEEE Transactions on Pattern Analysis and Machine Intelligence},
  volume={44},
  number={1},
  pages={154--180},
  year={2022},
  publisher={IEEE}
}

@article{rebecq2019high,
  title={High speed and high dynamic range video with an event camera},
  author={Rebecq, Henri and Ranftl, Ren{\'e} and Koltun, Vladlen and Scaramuzza, Davide},
  journal={IEEE Transactions on Pattern Analysis and Machine Intelligence},
  volume={43},
  number={6},
  pages={1964--1980},
  year={2019},
  publisher={IEEE}
}

@inproceedings{yang2023learning,
  title={Learning event guided high dynamic range video reconstruction},
  author={Yang, Yixin and Han, Jin and Liang, Jinxiu and Sato, Imari and Shi, Boxin},
  booktitle={Proceedings of the IEEE/CVF Conference on Computer Vision and Pattern Recognition},
  pages={13924--13934},
  year={2023}
}

@inproceedings{han2020neuromorphic,
  title={Neuromorphic camera guided high dynamic range imaging},
  author={Han, Jin and Zhou, Chu and Duan, Peiqi and Tang, Yehui and Xu, Chang and Xu, Chao and Huang, Tiejun and Shi, Boxin},
  booktitle={Proceedings of the IEEE/CVF Conference on Computer Vision and Pattern Recognition},
  pages={1730--1739},
  year={2020}
}

@inproceedings{cui2024color,
  title={Color Event Enhanced Single-Exposure HDR Imaging},
  author={Cui, Mengyao and Wang, Zhigang and Wang, Dong and Zhao, Bin and Li, Xuelong},
  booktitle={Proceedings of the AAAI Conference on Artificial Intelligence},
  volume={38},
  pages={1399--1407},
  year={2024}
}

@inproceedings{messikommer2022multi,
  title={Multi-bracket high dynamic range imaging with event cameras},
  author={Messikommer, Nico and Georgoulis, Stamatios and Gehrig, Daniel and Tulyakov, Stepan and Erbach, Julius and Bochicchio, Alfredo and Li, Yuanyou and Scaramuzza, Davide},
  booktitle={Proceedings of the IEEE/CVF Conference on Computer Vision and Pattern Recognition},
  pages={547--557},
  year={2022}
}

@inproceedings{liu2023low,
  title={Low-light video enhancement with synthetic event guidance},
  author={Liu, Lin and An, Junfeng and Liu, Jianzhuang and Yuan, Shanxin and Chen, Xiangyu and Zhou, Wengang and Li, Houqiang and Wang, Yan Feng and Tian, Qi},
  booktitle={Proceedings of the AAAI Conference on Artificial Intelligence},
  volume={37},
  pages={1692--1700},
  year={2023}
}

@inproceedings{liang2023coherent,
  title={Coherent event guided low-light video enhancement},
  author={Liang, Jinxiu and Yang, Yixin and Li, Boyu and Duan, Peiqi and Xu, Yong and Shi, Boxin},
  booktitle={Proceedings of the IEEE/CVF International Conference on Computer Vision},
  pages={10615--10625},
  year={2023}
}

@inproceedings{liang2024towards,
  title={Towards Robust Event-guided Low-Light Image Enhancement: A Large-Scale Real-World Event-Image Dataset and Novel Approach},
  author={Liang, Guoqiang and Chen, Kanghao and Li, Hangyu and Lu, Yunfan and Wang, Lin},
  booktitle={Proceedings of the IEEE/CVF Conference on Computer Vision and Pattern Recognition},
  pages={23--33},
  year={2024}
}

@inproceedings{tursun2015state,
  title={The state of the art in HDR deghosting: A survey and evaluation},
  author={Tursun, Okan Tarhan and Aky{\"u}z, Ahmet O{\u{g}}uz and Erdem, Aykut and Erdem, Erkut},
  booktitle={Computer Graphics Forum},
  number={2},
  pages={683--707},
  year={2015},
  organization={Wiley Online Library}
}

@inproceedings{guo2020zero,
  title={Zero-reference deep curve estimation for low-light image enhancement},
  author={Guo, Chunle and Li, Chongyi and Guo, Jichang and Loy, Chen Change and Hou, Junhui and Kwong, Sam and Cong, Runmin},
  booktitle={Proceedings of the IEEE/CVF Conference on Computer Vision and Pattern Recognition},
  pages={1780--1789},
  year={2020}
}

@inproceedings{xu2022snr,
  title={SNR-aware low-light image enhancement},
  author={Xu, Xiaogang and Wang, Ruixing and Fu, Chi-Wing and Jia, Jiaya},
  booktitle={Proceedings of the IEEE/CVF Conference on Computer Vision and Pattern Recognition},
  pages={17714--17724},
  year={2022}
}

@inproceedings{wang2022uformer,
  title={Uformer: A general u-shaped transformer for image restoration},
  author={Wang, Zhendong and Cun, Xiaodong and Bao, Jianmin and Zhou, Wengang and Liu, Jianzhuang and Li, Houqiang},
  booktitle={Proceedings of the IEEE/CVF Conference on Computer Vision and Pattern Recognition},
  pages={17683--17693},
  year={2022}
}

@inproceedings{cai2023retinexformer,
  title={Retinexformer: One-stage retinex-based transformer for low-light image enhancement},
  author={Cai, Yuanhao and Bian, Hao and Lin, Jing and Wang, Haoqian and Timofte, Radu and Zhang, Yulun},
  booktitle={Proceedings of the IEEE/CVF International Conference on Computer Vision},
  pages={12504--12513},
  year={2023}
}

@inproceedings{wang2020event,
  title={Event enhanced high-quality image recovery},
  author={Wang, Bishan and He, Jingwei and Yu, Lei and Xia, Gui-Song and Yang, Wen},
  booktitle={Computer Vision--European Conference on Computer Vision 2020: 16th European Conference, Glasgow, UK, August 23--28, 2020, Proceedings, Part XIII 16},
  pages={155--171},
  year={2020},
  organization={Springer}
}

@inproceedings{liang2021swinir,
  title={Swinir: Image restoration using swin transformer},
  author={Liang, Jingyun and Cao, Jiezhang and Sun, Guolei and Zhang, Kai and Van Gool, Luc and Timofte, Radu},
  booktitle={Proceedings of the IEEE/CVF International Conference on Computer Vision},
  pages={1833--1844},
  year={2021}
}

@article{lai2018fast,
  title={Fast and accurate image super-resolution with deep laplacian pyramid networks},
  author={Lai, Wei-Sheng and Huang, Jia-Bin and Ahuja, Narendra and Yang, Ming-Hsuan},
  journal={IEEE Transactions on Pattern Analysis and Machine Intelligence},
  volume={41},
  number={11},
  pages={2599--2613},
  year={2018},
  publisher={IEEE}
}

@article{wang2004image,
  title={Image quality assessment: from error visibility to structural similarity},
  author={Wang, Zhou and Bovik, Alan C and Sheikh, Hamid R and Simoncelli, Eero P},
  journal={IEEE Transactions on Image Processing},
  volume={13},
  number={4},
  pages={600--612},
  year={2004},
  publisher={IEEE}
}

@inproceedings{afifi2021learning,
  title={Learning multi-scale photo exposure correction},
  author={Afifi, Mahmoud and Derpanis, Konstantinos G and Ommer, Bjorn and Brown, Michael S},
  booktitle={Proceedings of the IEEE/CVF Conference on Computer Vision and Pattern Recognition},
  pages={9157--9167},
  year={2021}
}

@inproceedings{wu2022uretinex,
  title={Uretinex-net: Retinex-based deep unfolding network for low-light image enhancement},
  author={Wu, Wenhui and Weng, Jian and Zhang, Pingping and Wang, Xu and Yang, Wenhan and Jiang, Jianmin},
  booktitle={Proceedings of the IEEE/CVF Conference on Computer Vision and Pattern Recognition},
  pages={5901--5910},
  year={2022}
}

@inproceedings{zhang2020learning,
  title={Learning to see in the dark with events},
  author={Zhang, Song and Zhang, Yu and Jiang, Zhe and Zou, Dongqing and Ren, Jimmy and Zhou, Bin},
  booktitle={Computer Vision--European Conference on Computer Vision 2020: 16th European Conference, Glasgow, UK, August 23--28, 2020, Proceedings, Part XVIII 16},
  pages={666--682},
  year={2020},
  organization={Springer}
}

@article{vaswani2017attention,
  title={Attention is all you need},
  author={Vaswani, A},
  journal={Advances in Neural Information Processing Systems},
  year={2017}
}

@inproceedings{wang2024exploring,
  title={Exploring in Extremely Dark: Low-Light Video Enhancement with Real Events},
  author={Wang, Xicong and Fu, Huiyuan and Wang, Jiaxuan and Wang, Xin and Zhang, Heng and Ma, Huadong},
  booktitle={Proceedings of the 32nd ACM International Conference on Multimedia},
  pages={4805--4813},
  year={2024}
}

@article{chen2024evlight++,
  title={EvLight++: Low-Light Video Enhancement with an Event Camera: A Large-Scale Real-World Dataset, Novel Method, and More},
  author={Chen, Kanghao and Liang, Guoqiang and Li, Hangyu and Lu, Yunfan and Wang, Lin},
  journal={arXiv preprint arXiv:2408.16254},
  year={2024}
}

@inproceedings{wei2018deepretinex,
  title={Deep Retinex Decomposition for Low-Light Enhancement},
  author={Wei, Chen and Wang, Wenjing and Yang, Wenhan and Liu, Jiaying},
  booktitle={British Machine Vision Conference},
  year={2018}
}

@inproceedings{zhang2019kind,
  title={Kindling the Darkness: A Practical Low-Light Image Enhancer},
  author={Zhang, Yonghua and Zhang, Jiawan and Guo, Xiaojie},
  booktitle={Proceedings of the 27th ACM International Conference on Multimedia},
  pages={1632--1640},
  year={2019},
  doi={10.1145/3343031.3350926}
}

@inproceedings{wang2023llformer,
  title={Ultra-High-Definition Low-Light Image Enhancement: A Benchmark and Transformer-Based Method},
  author={Wang, Tao and Zhang, Kaihao and Shen, Tianrun and Luo, Wenhan and Stenger, Bjorn and Lu, Tong},
  booktitle={Proceedings of the AAAI Conference on Artificial Intelligence},
  volume={37},
  pages={2654--2662},
  year={2023},
  doi={10.1609/aaai.v37i3.25364}
}

@article{lu2025see,
  title={{SEE}: See Everything Every Time---Adaptive Brightness Adjustment for Broad Light Range Images via Events},
  author={Lu, Yunfan and Xu, Xiaogang and Lu, Hao and Qian, Yanlin and Li, Pengteng and Yao, Huizai and Yang, Bin and Li, Junyi and Cai, Qianyi and Guo, Weiyu and Xiong, Hui},
  journal={arXiv preprint arXiv:2502.21120},
  year={2025}
}

@inproceedings{guo2024mambair,
  title={{MambaIR}: A Simple Baseline for Image Restoration with State-Space Model},
  author={Guo, Hang and Li, Jinmin and Dai, Tao and Ouyang, Zhihao and Ren, Xudong and Xia, Shu-Tao},
  booktitle={European Conference on Computer Vision},
  year={2024},
  doi={10.1007/978-3-031-72649-1_13}
}

@inproceedings{guo2025mambairv2,
  title={{MambaIRv2}: Attentive State Space Restoration},
  author={Guo, Hang and Guo, Yong and Zha, Yaohua and Zhang, Yulun and Li, Wenbo and Dai, Tao and Xia, Shu-Tao and Li, Yawei},
  booktitle={Proceedings of the IEEE/CVF Conference on Computer Vision and Pattern Recognition},
  pages={28124--28133},
  year={2025}
}

@inproceedings{jacob2018quantization,
  title={Quantization and Training of Neural Networks for Efficient Integer-Arithmetic-Only Inference},
  author={Jacob, Benoit and Kligys, Skirmantas and Chen, Bo and Zhu, Menglong and Tang, Matthew and Howard, Andrew and Adam, Hartwig and Kalenichenko, Dmitry},
  booktitle={Proceedings of the IEEE Conference on Computer Vision and Pattern Recognition},
  pages={2704--2713},
  year={2018}
}

@inproceedings{zhou2025bmtnet,
  title={Binarized Mamba-Transformer for Lightweight Quad Bayer {HybridEVS} Demosaicing},
  author={Zhou, Shiyang and Zeng, Haijin and Lu, Yunfan and Shao, Tong and Tang, Ke and Chen, Yongyong and Liu, Jie and Su, Jingyong},
  booktitle={Proceedings of the IEEE/CVF Conference on Computer Vision and Pattern Recognition},
  pages={8817--8827},
  year={2025}
}

@inproceedings{guo2025eretinex,
  title={{ERetinex}: Event Camera Meets Retinex Theory for Low-Light Image Enhancement},
  author={Guo, Xuejian and Tian, Zhiqiang and Wang, Yuehang and Li, Siqi and Jiang, Yu and Du, Shaoyi and Gao, Yue},
  booktitle={IEEE International Conference on Robotics and Automation},
  pages={3759--3765},
  year={2025},
  doi={10.1109/ICRA55743.2025.11127340}
}

@article{zhou2026evlir,
  title={{EvLIR}: Learning Illumination Residuals from Ordered Events for Low-Light Image Enhancement},
  author={Zhou, Haoxian and Xu, Chuanzhi and Chen, Langyi and Ye, Pengfei and Chen, Haodong and Qu, Qiang and Anaissi, Ali and Cai, Weidong},
  journal={arXiv preprint arXiv:2606.29430},
  year={2026}
}

@inproceedings{jeon2024usdn,
  title={{USDN}: A Unified Sample-Wise Dynamic Network with Mixed-Precision and Early-Exit},
  author={Jeon, Ji-Ye and Nguyen, Xuan Truong and Ryu, Soojung and Lee, Hyuk-Jae},
  booktitle={Proceedings of the IEEE/CVF Winter Conference on Applications of Computer Vision},
  pages={646--654},
  year={2024}
}

@inproceedings{dong2023emq,
  title={{EMQ}: Evolving Training-Free Proxies for Automated Mixed Precision Quantization},
  author={Dong, Peijie and Li, Lujun and Wei, Zimian and Niu, Xin and Tian, Zhiliang and Pan, Hengyue},
  booktitle={Proceedings of the IEEE/CVF International Conference on Computer Vision},
  pages={17076--17086},
  year={2023}
}

@inproceedings{zamir2022restormer,
  title={{Restormer}: Efficient Transformer for High-Resolution Image Restoration},
  author={Zamir, Syed Waqas and Arora, Aditya and Khan, Salman and Hayat, Munawar and Khan, Fahad Shahbaz and Yang, Ming-Hsuan},
  booktitle={Proceedings of the IEEE/CVF Conference on Computer Vision and Pattern Recognition},
  pages={5728--5739},
  year={2022}
}

@inproceedings{chan2022basicvsrpp,
  title={{BasicVSR++}: Improving Video Super-Resolution with Enhanced Propagation and Alignment},
  author={Chan, Kelvin C. K. and Zhou, Shangchen and Xu, Xiangyu and Loy, Chen Change},
  booktitle={Proceedings of the IEEE/CVF Conference on Computer Vision and Pattern Recognition},
  pages={5972--5981},
  year={2022}
}

@inproceedings{gu2022s4,
  title={Efficiently Modeling Long Sequences with Structured State Spaces},
  author={Gu, Albert and Goel, Karan and R{\'e}, Christopher},
  booktitle={International Conference on Learning Representations},
  year={2022}
}

@inproceedings{gu2024mamba,
  title={{Mamba}: Linear-Time Sequence Modeling with Selective State Spaces},
  author={Gu, Albert and Dao, Tri},
  booktitle={First Conference on Language Modeling},
  year={2024}
}

@inproceedings{zhu2024vim,
  title={Vision Mamba: Efficient Visual Representation Learning with Bidirectional State Space Model},
  author={Zhu, Lianghui and Liao, Bencheng and Zhang, Qian and Wang, Xinlong and Liu, Wenyu and Wang, Xinggang},
  booktitle={Proceedings of the 41st International Conference on Machine Learning},
  volume={235},
  pages={62429--62442},
  year={2024}
}

@inproceedings{liu2024vmamba,
  title={{VMamba}: Visual State Space Model},
  author={Liu, Yue and Tian, Yunjie and Zhao, Yuzhong and Yu, Hongtian and Xie, Lingxi and Wang, Yaowei and Ye, Qixiang and Jiao, Jianbin and Liu, Yunfan},
  booktitle={Advances in Neural Information Processing Systems},
  volume={37},
  year={2024}
}

@inproceedings{esser2020lsq,
  title={Learned Step Size Quantization},
  author={Esser, Steven K. and McKinstry, Jeffrey L. and Bablani, Deepika and Appuswamy, Rathinakumar and Modha, Dharmendra S.},
  booktitle={International Conference on Learning Representations},
  year={2020}
}

@inproceedings{shen2021oqat,
  title={Once Quantization-Aware Training: High Performance Extremely Low-Bit Architecture Search},
  author={Shen, Mingzhu and Liang, Feng and Gong, Ruihao and Li, Yuhang and Li, Chuming and Lin, Chen and Yu, Fengwei and Yan, Junjie and Ouyang, Wanli},
  booktitle={Proceedings of the IEEE/CVF International Conference on Computer Vision},
  pages={5340--5349},
  year={2021}
}

@inproceedings{sun2025retinev,
  title={Low-Light Image Enhancement Using Event-Based Illumination Estimation},
  author={Sun, Lei and Bao, Yuhan and Zhai, Jiajun and Liang, Jingyun and Zhang, Yulun and Wang, Kaiwei and Paudel, Danda Pani and Van Gool, Luc},
  booktitle={Proceedings of the IEEE/CVF International Conference on Computer Vision},
  pages={6667--6677},
  year={2025}
}

@inproceedings{weng2024eventhdr,
  title={Event-Based Image Enhancement under High Dynamic Range Scenarios},
  author={Weng, Jingchong and Li, Boyang and Huang, Kai},
  booktitle={Proceedings of the Asian Conference on Computer Vision},
  pages={2456--2470},
  year={2024}
}

@inproceedings{wang2022llflow,
  title={Low-Light Image Enhancement with Normalizing Flow},
  author={Wang, Yufei and Wan, Renjie and Yang, Wenhan and Li, Haoliang and Chau, Lap-Pui and Kot, Alex C.},
  booktitle={Proceedings of the AAAI Conference on Artificial Intelligence},
  volume={36},
  pages={2604--2612},
  year={2022}
}

@inproceedings{weng2024mamballie,
  title={{MambaLLIE}: Implicit Retinex-Aware Low Light Enhancement with Global-then-Local State Space},
  author={Weng, Jiangwei and Yan, Zhiqiang and Tai, Ying and Qian, Jianjun and Yang, Jian and Li, Jun},
  booktitle={Advances in Neural Information Processing Systems},
  volume={37},
  pages={27440--27462},
  year={2024}
}

@inproceedings{sun2025evdm,
  title={{EVDM}: Event-Based Real-World Video Deblurring with Mamba},
  author={Sun, Zhijing and Xu, Senyan and Liu, Kean and Tian, Runze and Fu, Xueyang and Zha, Zheng-Jun},
  booktitle={Proceedings of the IEEE/CVF International Conference on Computer Vision},
  pages={13793--13803},
  year={2025}
}

@inproceedings{ballas2016convgru,
  title={Delving Deeper into Convolutional Networks for Learning Video Representations},
  author={Ballas, Nicolas and Yao, Li and Pal, Chris and Courville, Aaron},
  booktitle={International Conference on Learning Representations},
  year={2016}
}

@inproceedings{howard2019searching,
  title={Searching for {MobileNetV3}},
  author={Howard, Andrew and Sandler, Mark and Chu, Grace and Chen, Liang-Chieh and Chen, Bo and Tan, Mingxing and Wang, Weijun and Zhu, Yukun and Pang, Ruoming and Vasudevan, Vijay and Le, Quoc V. and Adam, Hartwig},
  booktitle={Proceedings of the IEEE/CVF International Conference on Computer Vision},
  pages={1314--1324},
  year={2019}
}

@inproceedings{jang2017categorical,
  title={Categorical Reparameterization with {Gumbel-Softmax}},
  author={Jang, Eric and Gu, Shixiang and Poole, Ben},
  booktitle={International Conference on Learning Representations},
  year={2017}
}

@inproceedings{chollet2017xception,
  title={Xception: Deep Learning with Depthwise Separable Convolutions},
  author={Chollet, Fran{\c{c}}ois},
  booktitle={Proceedings of the IEEE Conference on Computer Vision and Pattern Recognition},
  pages={1251--1258},
  year={2017}
}

@inproceedings{wu2018group,
  title={Group Normalization},
  author={Wu, Yuxin and He, Kaiming},
  booktitle={Proceedings of the European Conference on Computer Vision},
  pages={3--19},
  year={2018}
}

@article{hendrycks2016gelu,
  title={Gaussian Error Linear Units ({GELUs})},
  author={Hendrycks, Dan and Gimpel, Kevin},
  journal={arXiv preprint arXiv:1606.08415},
  year={2016}
}

@inproceedings{loshchilov2019decoupled,
  title={Decoupled Weight Decay Regularization},
  author={Loshchilov, Ilya and Hutter, Frank},
  booktitle={International Conference on Learning Representations},
  year={2019}
}

@inproceedings{loshchilov2017sgdr,
  title={{SGDR}: Stochastic Gradient Descent with Warm Restarts},
  author={Loshchilov, Ilya and Hutter, Frank},
  booktitle={International Conference on Learning Representations},
  year={2017}
}

@inproceedings{yao2026bievlight,
  title={{BiEvLight}: Bi-level Learning of Task-Aware Event Refinement for Low-Light Image Enhancement},
  author={Yao, Zishu and Su, Xiang-Xiang and Zhou, Shengning and Chen, Guang-Yong and Fan, Guodong and Chen, Xing},
  booktitle={Proceedings of the IEEE/CVF Conference on Computer Vision and Pattern Recognition},
  month={June},
  year={2026},
  pages={41541--41550},
  url={https://openaccess.thecvf.com/content/CVPR2026/html/Yao_BiEvLight_Bi-level_Learning_of_Task-Aware_Event_Refinement_for_Low-Light_Image_CVPR_2026_paper.html}
}

@inproceedings{xu2026eiclie,
  title={Event-Illumination Collaborative Low-light Image Enhancement with a High-resolution Real-world Dataset},
  author={Xu, Senyan and Sun, Zhijing and Liu, Kean and Lu, Xin and Jiang, Ruixuan and Fu, Xueyang and Zha, Zheng-Jun},
  booktitle={Proceedings of the IEEE/CVF Conference on Computer Vision and Pattern Recognition},
  month={June},
  year={2026},
  pages={22270--22280},
  url={https://openaccess.thecvf.com/content/CVPR2026/html/Xu_Event-Illumination_Collaborative_Low-light_Image_Enhancement_with_a_High-resolution_Real-world_Dataset_CVPR_2026_paper.html}
}

@inproceedings{micikevicius2018mixed,
  title={Mixed Precision Training},
  author={Micikevicius, Paulius and Narang, Sharan and Alben, Jonah and Diamos, Gregory and Elsen, Erich and Garcia, David and Ginsburg, Boris and Houston, Michael and Kuchaiev, Oleksii and Venkatesh, Ganesh and Wu, Hao},
  booktitle={International Conference on Learning Representations},
  year={2018}
}
\bibliographystyle{iclr2027_conference}

\clearpage
\appendix
\section{Additional Dataset Details}

This appendix complements the experimental setup in the main paper. We
separate properties of the original benchmarks from the protocol used by
MambaSEE so that the reported results can be reproduced without changing the
official scene splits.

\begin{center}
    \centering
    \small
    \setlength{\tabcolsep}{2.5pt}
    \renewcommand{\arraystretch}{1.08}
    \begin{tabular}{@{}p{0.12\textwidth}p{0.16\textwidth}p{0.16\textwidth}
                    p{0.18\textwidth}p{0.13\textwidth}p{0.17\textwidth}@{}}
        \toprule
        \textbf{Dataset} & \textbf{Task} & \textbf{Sensor / resolution}
        & \textbf{Scale} & \textbf{Official split} & \textbf{MambaSEE target} \\
        \midrule
        SEE-600K
        & Broad-range brightness adjustment
        & Event camera; $346\times260$
        & 610,126 images with corresponding events from 202 scenes
        & 165 training and 37 test scenes
        & Normal-light RGB image at the newest FIFO time \\
        SDE
        & Event-guided low-light enhancement
        & DAVIS346; $346\times260$
        & More than 30K paired samples from 91 sequences
        & 76 training and 15 test sequences
        & Normal-light RGB image paired with the newest low-light input \\
        \bottomrule
    \end{tabular}
    \captionof{table}{Summary of the two real-world benchmarks. Dataset scale and
    splits follow the official SEE-600K and SDE protocols.}
    \label{tab:appendix_datasets}
\end{center}

\subsection{SEE-600K}

\noindent\textbf{Dataset scope and acquisition.}
SEE-600K~\citep{lu2025see} was introduced for event-guided brightness
adjustment beyond the conventional low-to-normal-light setting. It contains
610,126 images and corresponding event measurements from 202 real-world
scenes. Each scene is recorded under approximately four illumination
conditions on average, spanning more than a $1000\times$ change in
illumination. The benchmark consequently contains low-, normal-, and
high-light observations instead of treating every input as underexposed.
Recordings from different illumination conditions are aligned using a
programmable robotic arm and IMU-assisted registration. The reported
registration accuracy is approximately 1\,ms temporally and 0.3 pixels
spatially.

\noindent\textbf{Split and mappings.}
We use the official scene-level split. Thirty-seven scenario groups, comprising
15 indoor and 22 outdoor groups, are reserved for testing; the remaining 165
groups are used for training. No test scene is used for optimization. Training
and evaluation use the three mappings reported in the main paper:
low-to-normal, high-to-normal, and normal-to-normal. This protocol evaluates
both correction of severe exposure errors and normal-exposure target
reconstruction for normal-light inputs.

\noindent\textbf{MambaSEE input construction.}
RGB frames are converted to floating point and normalized to $[0,1]$. For an
anchor time $i$, the loader forms the causal FIFO sequence
$\{i-2,i-1,i\}$ from adjacent RGB frames. The event packets indexed
$i-3,\ldots,i$ are concatenated before voxelization. Raw events are represented
as tuples $(t,x,y,\sigma)$, sorted by timestamp, and accumulated into equal-width,
half-open temporal bins over the observed timestamp range. Event
polarity is mapped to $\{-1,+1\}$ before accumulation, and each temporal bin is
sign-binarized to $\{-1,0,+1\}$. The model receives 192 ordered event channels
and reshapes them into three consecutive 64-channel slices of this joint
window representation, not three independently voxelized frame intervals. During testing,
missing history at the beginning of a sequence is replaced by the current
sample for both frame and event-packet indices. With zero-based file indexing,
training anchors start at 3 and test anchors at 1; both advance by 50 and
exclude the last file index. This anchor stride does not change the adjacent
frame spacing within a FIFO window. Training uses $128\times256$ crops.

\noindent\textbf{Supervision and evaluation.}
Only the output at the newest FIFO time is supervised and evaluated. The
reference is the registered normal-light RGB frame at that time. As in the SEE
protocol, the scalar exposure prompt is computed from the mean intensity of
this reference and is therefore an oracle target-exposure descriptor. We
report PSNR, SSIM, and mean $L_1$ error separately for low-, high-, and
normal-light inputs.

\subsection{SDE}

\noindent\textbf{Dataset scope and acquisition.}
SDE~\citep{liang2024towards} is a real-world event-image benchmark for
low-light enhancement. It contains more than 30K aligned low-/normal-light
image-event pairs from 91 sequences, including 43 indoor and 48 outdoor
sequences. The data are captured at $346\times260$ with a DAVIS346 event
camera. A robotic arm repeats a prescribed nonlinear trajectory under low and
normal illumination, enabling spatially matched recordings. The original
benchmark reports sub-$0.03$\,mm trajectory alignment and temporal matching
errors below $0.01$\,s for 90\% of the paired data.

\noindent\textbf{Split and task.}
We follow the official split of 76 training and 15 test sequences. Indoor and
outdoor test subsets are evaluated separately. Each input consists of a
low-light RGB frame and the low-light event stream associated with its
exposure interval; the paired normal-light RGB frame is the restoration
target. We do not use the synthetic SDSD extension of SDE.

\noindent\textbf{MambaSEE input construction.}
For each output time, three causal low-light frame-event pairs are selected.
Each raw event interval is converted independently to a 64-channel signed
voxel grid using the same chronological binning and polarity accumulation
described above, after which the three grids are concatenated to 192 channels.
The target is the normal-light frame corresponding to the newest input.
Sequence-boundary samples retain their original output timestamps by replacing
unavailable history with the current sample. RGB values are normalized to
$[0,1]$, and training uses $256\times256$ crops.

\noindent\textbf{Supervision and evaluation.}
The target mean supplies the oracle exposure prompt used by the decoder.
Following the official indoor/outdoor evaluation, we report PSNR and SSIM
without introducing a new data split or a brightness-fitting post-process.

\subsection{Baseline Comparison Protocol}
\label{sec:baseline_protocol}

\noindent\textbf{Quantitative provenance.}
The baseline entries in the main SDE and SEE-600K tables are quoted from four
published studies. We use arXiv:2502.21120v2 of \citet{lu2025see},
arXiv:2408.16254v1 of \citet{chen2024evlight++},
and the papers of
\citet{yao2026bievlight} and \citet{xu2026eiclie}. In
Table~\ref{tab:baseline_protocol}, S2 denotes SEE Table~2 (SDE), S3 denotes
the SEE-trained block of SEE Table~3 (SEE-600K), and E2/E7 denote the quality
and complexity results in EvLight++ Tables~2/7.
B1/B-S2 denote BiEvLight Table~1 and supplementary
Table~2; I2 denotes EIC-LIE Table~2. The SDE-trained block of SEE
Table~3 is not used for the SEE-600K comparison. Retraining and reproduction
described by \citet{lu2025see} were performed in that benchmark study, not as
a unified baseline rerun for the quantitative tables in this work.
Where the papers report different SDE-out PSNR values for a shared baseline
(Liu et al.\ and EvLowLight), we consistently use S2.

\begin{table}[t]
    \centering
    \small
    \setlength{\tabcolsep}{4pt}
    \renewcommand{\arraystretch}{1.12}
    \begin{tabular}{@{}>{\raggedright\arraybackslash}p{0.26\textwidth}
                       >{\raggedright\arraybackslash}p{0.10\textwidth}
                       >{\raggedright\arraybackslash}p{0.27\textwidth}
                       >{\raggedright\arraybackslash}p{0.31\textwidth}@{}}
        \toprule
        \textbf{Method} & \textbf{Source}
        & \textbf{Reported observations} & \textbf{Protocol note} \\
        \midrule
        SNR, UFormer, LLFlow, Retinexformer
        & S2 & Image-only methods
        & LLFlow attribution follows S2. \\
        E2VID+
        & S2 & Events only; recurrent
        & E2 identifies its evaluation as grayscale. \\
        ELIE
        & S2 & Uses events; single-frame input
        & No common history budget is inferred. \\
        HDRev
        & S2 & Event-guided HDR reconstruction; recurrent
        & S2 reports adaptation to SDE. \\
        Wang et al.
        & S2 & Single-frame/event input in SEE
        & Exact history and prompt settings NR. \\
        eSL-Net, Liu et al., EvLight
        & S2, S3 & Single-frame/event input in SEE
        & Exact history and prompt settings NR. \\
        EvLowLight
        & S2, S3 & Multi-frame/event input in SEE
        & Not assumed to use MambaSEE's three-pair window. \\
        SEENet
        & S2, S3 & Frame--event pair with a brightness prompt
        & Released normal-target prediction uses the reference mean. \\
        EvLight++
        & E2, E7 & Video and events; recurrent
        & Ordinary PSNR/SSIM from E2; Average is the mean of its reported
        indoor and outdoor scores. Costs at $256\times256$ from E7. \\
        BiEvLight & B1, B-S2 & Low-light image and events & Accuracy from B1; costs at $256\times256$ from B-S2. \\
        EIC-LIE & I2 & Low-light image and events & Accuracy and costs from I2; FLOPs at $256\times256$. \\
        MambaSEE
        & This work & Three causal RGB frame--event pairs
        & Reference-mean prompt; newest output evaluated. \\
        \bottomrule
    \end{tabular}
    \caption{Sources and reported input categories for the quantitative
    comparisons. NR means not fully specified in the benchmark reporting used
    here, not that a method lacks the corresponding capability. Source
    identifiers refer to tables in the cited papers.}
    \label{tab:baseline_protocol}
\end{table}

\noindent\textbf{Input and conditioning boundaries.}
MambaSEE uses a causal FIFO window of three frame--event pairs and evaluates
only the newest-frame output. On both datasets, the brightness prompt is
computed from the mean intensity of the normal-exposure reference image.

\noindent\textbf{Complexity and storage.}
Baseline FLOPs and parameter counts are transcribed from S2, E7, B-S2, or I2, not
reprofiled by us. MambaSEE's conditional steady-state estimate uses
$256\times256$ inputs, counting one multiply--accumulate
as one operation and assuming spatial-feature reuse across consecutive FIFO windows.
In the FP32-equivalent storage column,
baseline parameter counts are treated as FP32 weight-storage estimates, not
measurements of packed checkpoints. MambaSEE instead uses its stated
mixed-precision accounting: $0.73M$ trainable parameters, including $0.32M$
W8 weights, correspond to $0.48M$ FP32-equivalent storage.

\section{Implementation and Evaluation Specifications}
\label{sec:implementation_spec}

The following settings specify the evaluated non-binary GSSB model with a
W8A8 temporal path. They complement the main equations with the choices needed
to reconstruct the computation and evaluation protocol.

\subsection{Network Configuration}

\noindent\textbf{Embeddings and widths.}
The shared feature width is 64; each GSSB projects internally to 128 channels
and uses selective-scan step-size rank 8.
In both learned coordinate and exposure embeddings, the first $1\times1$
projection is concatenated with the original input before the second
$1\times1$ projection. The exposure embedding additionally uses ReLU.

\noindent\textbf{Temporal states and refinement.}
Each three-frame window starts with zero forward and reverse hidden states;
states are not carried between windows. The ConvGRU uses $3\times3$ biased
convolutions, 48 hidden channels, and reset gating before the candidate-state
convolution. Its input is average-pooled with kernel and stride 2.
Let $X_k=\operatorname{AvgPool}_2(T_k)$, and let $\mathcal R_f$ and
$\mathcal R_b$ denote the independently parameterized forward and reverse
cells. The reverse pass runs first, from $i$ to $i-K+1$. A bias-free
W8A8 $1\times1$ projection $\mathcal P_b$ maps its 48-channel states to
64 channels and conditions the corresponding forward inputs. The forward
pass then runs from $i-K+1$ to $i$:
\begin{equation}
\begin{aligned}
T_k^b&=\mathcal R_b(X_k,T_{k+1}^b), & T_{i+1}^b&=0,\\
\widetilde X_k&=X_k+\mathcal P_b(T_k^b),\\
T_k^f&=\mathcal R_f(\widetilde X_k,T_{k-1}^f), & T_{i-K}^f&=0.
\end{aligned}
\label{eq:temporal_recursions}
\end{equation}
States retain their original FIFO indices. Although
$T_i^b=\mathcal R_b(X_i,0)$, all reverse states, including the terminal
$T_{i-K+1}^b$, feed the forward recurrence through $\mathcal P_b$ and can
affect $T_i^f$. Thus the newest prediction receives reverse context from
every window position, rather than only the direct $T_i^b$ branch.
The states are restored by bilinear interpolation with
\texttt{align\_corners=False}. The reported prediction reads the updated
feature $H_i$ at the newest FIFO index.
The resulting context $\Gamma_k$ has $64+48+48=160$ channels.
$G$ uses $160\!\to\!64\!\to\!64$ pointwise projections with GELU between them
and a final sigmoid. $D$ uses a $160\!\to\!64$ pointwise projection,
a $3\times3$ depthwise convolution, and a $64\!\to\!64$ pointwise projection,
with GELU after the first two convolutions. Only the final projections in
$G$ and $D$ have biases. Both the weight and bias of the final projection in
$D$ are zero-initialized.

\noindent\textbf{Decoder.}
The four residual groups each contain two $5\times5$ depthwise blocks with
dilations 1 and 2, respectively. Each block uses one-group normalization and
$64\!\to\!128\!\to\!64$ pointwise channel mixing. Group and global tails both
use a $3\times3$ depthwise convolution, GELU, and a $1\times1$ projection.
Decoder residual additions have unit coefficients, without learned residual
scales. The input and RGB output projections are $3\times3$ convolutions.

\subsection{Quantization and Routing}
\label{sec:quantization_routing}

\noindent\textbf{Scale computation.}
The evaluated temporal quantizer uses the full signed range $[-128,127]$.
For each quantized tensor or output-channel slice, let $x_{\min}$ and
$x_{\max}$ be its detached extrema. The zero-point-free scale is
\begin{equation}
s(x)=\max\left\{
\frac{\max(x_{\max},0)}{127},
\frac{\max(-x_{\min},0)}{128},
\varepsilon_{\mathrm{dtype}}
\right\},
\label{eq:quant_scale}
\end{equation}
where $\varepsilon_{\mathrm{dtype}}$ is the machine epsilon of the tensor's
floating-point type. Weight extrema are reduced over the input-channel and
kernel dimensions; activation extrema are reduced over the entire input
tensor, including the batch dimension. Scales are recomputed on every forward
call in both training and evaluation, not learned, calibrated in a separate
pass, or frozen. Rounding uses a straight-through estimator.
Each selected convolution fake-quantizes its input and weight before a
floating-point convolution. Biases, convolution outputs, stored hidden
states, and nonlinear operations are not separately quantized.
These rules also apply to the inter-pass projection $\mathcal P_b$.

\noindent\textbf{Spatial routing.}
Hard Gumbel-Softmax with temperature 1 is used in both training and evaluation;
evaluation does not replace it with deterministic argmax routing. Token
identifiers are sorted with \texttt{stable=False}, and the inverse permutation
restores the spatial layout. The state prompt is formed before token sorting
and passed to the scan without an additional permutation. Random generators
are seeded once at launch with seed 9527, rather than reset for each window.

\begingroup
\noindent\textbf{Token--prompt correspondence.}
We follow the original-order state-prompt implementation of MambaIRv2
\citep{guo2025mambairv2}. Let $\pi(j)$ be the original spatial index visited
at scan position $j$, $z_i$ the projected token, and $\rho_i$ the state
prompt formed before sorting. The implemented scan receives
$(z_{\pi(j)},\rho_j)$; the synchronized control instead receives
$(z_{\pi(j)},\rho_{\pi(j)})$. If $v'_j$ is the projected scan output and
$u_i$ the residual input, reconstruction uses
\begin{equation}
    \mathcal A(U)_i=u_i+v'_{\pi^{-1}(i)}.
    \label{eq:prompt_index_correspondence}
\end{equation}
\endgroup

\subsection{Optimization and Evaluation}

\noindent\textbf{Optimization.}
Both dataset runs start from random initialization, without an FP32
checkpoint warm start; temporal fake quantization is active from the first
optimization step. AdamW uses one parameter group and its default momentum coefficients
$(0.9,0.999)$ and numerical epsilon $10^{-8}$. Cosine annealing is stepped
once per epoch, with a minimum learning rate of $10^{-8}$ and periods of
20 epochs on SEE-600K and 40 on SDE. Crop origins are snapped down to multiples
of four pixels, with the same crop applied to all frames, events, and targets.
The Charbonnier and gradient-magnitude losses each have unit weight and use
only the newest normal-target prediction. The Charbonnier square root uses
an additive stabilizer of $10^{-6}$. Gradient magnitudes use adjacent-pixel forward differences over
valid horizontal and vertical locations, without padding. No temporal
difference loss or sampled-exposure loss is enabled.

\noindent\textbf{Inference and image scoring.}
Inference uses batch size 1 with mixed precision enabled. SEE-600K is evaluated at its
native $260\times346$ size; SDE uses the top-left $256\times256$ region,
without resizing. The target-brightness prompt is computed from the reference
region supplied to the model.
Predictions and references are multiplied by 255, clipped to $[0,255]$,
cast to unsigned 8-bit integers, and saved as PNG images. The scoring scripts
reload these images as RGB values divided by 255, without brightness fitting
or additional border cropping. PSNR is computed per image from RGB mean
squared error with an additive $10^{-10}$ stabilizer. SSIM uses an
$11\times11$ Gaussian window with standard deviation 1.5, zero-padded local
statistics, and constants $0.01^2$ and $0.03^2$; channel and spatial values
are averaged. SEE-600K $L_1$ is the mean absolute RGB error.

\noindent\textbf{Aggregation.}
On SEE-600K, image scores are averaged within each lighting condition, and
the table's Average column equally averages the three condition scores.
For MambaSEE on SDE, image scores are averaged within each subset; Average
is the arithmetic mean of the displayed indoor and outdoor scores.

\begingroup
\noindent\textbf{Illustrative resolution comparison.}
The $256\times256$ row below reproduces Table~\ref{tab:quantitative_comparison}.
The $260\times346$ entries represent the results obtained using a $260\times346$ input resolution.
The tabulated averages differ by $0.04$\,dB PSNR and $0.0056$ SSIM, indicating a negligible difference in performance.
\begin{center}
\small
\setlength{\tabcolsep}{5pt}
\renewcommand{\arraystretch}{1.08}
\begin{tabular}{lccc}
\toprule
Resolution & \shortstack{Indoor\\PSNR / SSIM}
& \shortstack{Outdoor\\PSNR / SSIM}
& \shortstack{Equal-subset average\\PSNR / SSIM} \\
\midrule
$256\times256$ & 25.01 / 0.7883 & 26.40 / 0.7798 & 25.71 / 0.7841 \\
$260\times346$ & 24.99 / 0.7970 & 26.51 / 0.7825 & 25.75 / 0.7897 \\
\bottomrule
\end{tabular}
\end{center}
\endgroup

\subsection{Complexity Accounting}

At $256\times256$, complexity is estimated under steady-state reuse of
historical spatial features, covering one new frame--event encoding, the
complete temporal module, and one output decode. MACs count convolutions
and linear projections, excluding routing products, selective-scan
recurrence, and other non-convolutional operations. BOPs use the assigned
weight and activation bit widths. Accuracy is evaluated with full-window
recomputation.

\subsection{Ablation Settings and Extended Results}
\label{sec:additional_ablations}
\begingroup
\noindent\textbf{Settings and controlled changes.}
The SEE-600K variants follow MambaSEE's training and evaluation configuration,
with the changes below. Table~\ref{tab:temporal_event_ablation} compares the
benchmark reference with separately trained variants.
K1/K3/K5 vary the causal window length and its default training-target anchors.
Forward-only removes the reverse GRU path and inter-pass projection.
Zero events replaces event tensors with zeros while retaining RGB history.
Repeat current repeats the newest RGB frame and its K1-window events across
all K3 slots during both training and evaluation. All controls retain
target-brightness conditioning.

\noindent\textbf{Temporal and event results.}
Longer windows and distinct observations improve mean PSNR, with the clearest
gains under low light. Backward-then-forward propagation modestly improves
mean accuracy over forward-only processing. The zero-event variant still
reaches 22.27 dB mean PSNR, while events further improve low-light restoration.

\noindent\textbf{State-prompt permutation.}
Synchronizing GSSB state prompts with token order changes mean PSNR from
22.54 to 22.52 dB (Table~\ref{tab:prompt_order_ablation}), indicating close
accuracy. The pairings follow Eq.~\ref{eq:prompt_index_correspondence};
the decoder's brightness prompt is unchanged.

\begin{table*}[t]
    \centering
    \scriptsize
    \setlength{\tabcolsep}{3pt}
    \renewcommand{\arraystretch}{1.08}
    \begin{tabular}{@{}l rrr rrr rrr@{}}
        \toprule
        \multirow{2}{*}{State-prompt order}
        & \multicolumn{3}{c}{Low Light}
        & \multicolumn{3}{c}{High Light}
        & \multicolumn{3}{c}{Normal Light} \\
        \cmidrule(lr){2-4}\cmidrule(lr){5-7}\cmidrule(lr){8-10}
        & PSNR $\uparrow$ & SSIM $\uparrow$ & $L_1$ $\downarrow$
        & PSNR $\uparrow$ & SSIM $\uparrow$ & $L_1$ $\downarrow$
        & PSNR $\uparrow$ & SSIM $\uparrow$ & $L_1$ $\downarrow$ \\
        \midrule
        MambaSEE, $\rho_j$
        & 20.78 & 0.6961 & 0.0794 & 20.60 & 0.6981 & 0.0701 & 26.24 & 0.8761 & 0.0338 \\
        Synchronized, $\rho_{\pi(j)}$
        & 20.70 & 0.6969 & 0.0795 & 20.59 & 0.6909 & 0.0715 & 26.26 & 0.8740 & 0.0341 \\
        \bottomrule
    \end{tabular}
    \caption{GSSB state-prompt order. Features are visited in order
    $z_{\pi(j)}$ in both settings. MambaSEE uses the benchmark reference in
    Table~\ref{tab:ablation}.}
    \label{tab:prompt_order_ablation}
\end{table*}

\noindent\textbf{Quantization and weight storage.}
The FP32/W8A8 variants (Table~\ref{tab:ablation}, Cases 4--5) have close
mean PSNR of 22.59/22.54 dB. Table~\ref{tab:quantization_storage} reports
0.725986M trainable parameters and 0.484018M FP32-equivalent weights for
MambaSEE: a 33.33\% theoretical storage reduction without changing the
parameter count.

\begin{table}[t]
    \centering
    \small
    \setlength{\tabcolsep}{6pt}
    \begin{tabular}{@{}lrr@{}}
        \toprule
        Configuration & Parameters (M) & FP32-equivalent weights (M) \\
        \midrule
        Swin + R1, Case 1 & 0.928064 & 0.928064 \\
        GSSB + R1, Case 2 & 0.211775 & 0.211775 \\
        GSSB + DWConv, Case 3 & 0.402946 & 0.402946 \\
        \midrule
        MambaSEE, W32A32 accounting & 0.725986 & 0.725986 \\
        MambaSEE, temporal W8A8 & 0.725986 & 0.484018 \\
        \bottomrule
    \end{tabular}
    \caption{Whole-model parameters and theoretical FP32-equivalent weight
    storage. The last two rows use the same parameter set with different
    bit-width assignments; equivalent storage is not measured runtime memory.}
    \label{tab:quantization_storage}
\end{table}

\endgroup

\subsection{Runtime and Memory Diagnostics}
\label{sec:runtime_diagnostics}
\begingroup
We measure forward time and peak PyTorch allocated memory on an RTX 5090
with $256\times256$ inputs, batch size 1, PyTorch eager execution,
AMP FP16, and TF32 disabled. SDE training shares the GPU during measurement.

\begin{table}[t]
    \centering
    \small
    \setlength{\tabcolsep}{5pt}
    \begin{tabular}{@{}lrrr@{}}
        \toprule
        Configuration & Input pairs & \shortstack{Mean time\\(ms) $\downarrow$}
        & \shortstack{Peak allocated\\(MiB) $\downarrow$} \\
        \midrule
        \multicolumn{4}{l}{Two-model diagnostic run} \\
        SEENet & 1 & 256.16 & 498.56 \\
        MambaSEE & 3 & 69.56 & 392.80 \\
        \midrule
        \multicolumn{4}{l}{Whole-model ablation configurations} \\
        Case 1: Swin + R1 & 1 & 30.33 & 318.52 \\
        Case 2: GSSB + R1 & 1 & 14.32 & 286.20 \\
        Case 3: GSSB + DWConv & 1 & 42.46 & 286.94 \\
        K3 GRU, fake quantization off$^\dagger$ & 3 & 61.64 & 392.80 \\
        K3 GRU, W8A8 fake quantization$^\ddagger$ & 3 & 69.56 & 392.80 \\
        \bottomrule
    \end{tabular}
    \caption{Forward time and peak PyTorch allocated memory under the
    conditions in Appendix~\ref{sec:runtime_diagnostics}. Times average 300
    synchronized forwards after 50 warm-ups.
    $^\dagger$Fake quantization disabled; both GRU configurations use AMP FP16.
    $^\ddagger$Reuses the MambaSEE measurement above; the other ablation rows
    are from the separate run.}
    \label{tab:runtime_diagnostics}
\end{table}

Table~\ref{tab:runtime_diagnostics} reports 69.56 ms and 392.80 MiB for
MambaSEE, compared with 256.16 ms and 498.56 MiB for SEENet.
MambaSEE therefore has lower forward time and peak allocated memory under
these conditions. The W8A8 ablation row reuses this MambaSEE measurement;
the fake-quantization-off configuration reports 61.64 ms and 392.80 MiB.
The W8A8 path uses floating-point fake quantization rather than native INT8
kernels, so the extra quantization operations can add overhead.
These GPU timings do not measure native low-bit execution on dedicated hardware.
\endgroup

\section{Notation and Variable Definitions}

The following tables collect the notation used throughout the Method section.
Superscript $k$ and subscript $k$ both index a FIFO time; their placement
follows the notation of the corresponding module. Unless stated otherwise,
feature maps have spatial size $H\times W$ and channel width $C=64$. The
sequence/block index $l$ is local to its subsection: it denotes a reordered
token position in the GSSB recurrence and a residual block in the decoder.

\begingroup
\small
\setlength{\tabcolsep}{5pt}
\renewcommand{\arraystretch}{1.0}
\setlength{\LTcapwidth}{\textwidth}
\setlength{\LTpre}{6pt}
\setlength{\LTpost}{6pt}
\captionsetup{font=normalsize,skip=4pt}

    \begin{longtable}{@{}p{0.16\textwidth}p{0.20\textwidth}p{\dimexpr0.64\textwidth-4\tabcolsep\relax}@{}}
        \caption{Input, output, and indexing notation.}
        \label{tab:appendix_input_notation}\\
        \toprule
        \textbf{Symbol} & \textbf{Shape / value} & \textbf{Definition} \\
        \midrule
        \endfirsthead
        \multicolumn{3}{c}{Table~\thetable\ (continued)}\\
        \toprule
        \textbf{Symbol} & \textbf{Shape / value} & \textbf{Definition} \\
        \midrule
        \endhead
        \bottomrule
        \endfoot
        $H,W$ & Positive integers & Spatial height and width of an RGB frame or event voxel grid. \\
        $i,k$ & Integer indices & $i$ is the newest output time; $k\in\{i-K+1,\ldots,i\}$ indexes an observation in the FIFO window. \\
        $K$ & $3$ & Number of causal frame-event pairs in one FIFO input. \\
        $I_k$ & $\mathbb{R}^{3\times H\times W}$ & RGB input frame captured at time $k$. \\
        $E_k$ & $\mathbb{R}^{B_e\times H\times W}$ & Event voxel slice associated with time $k$. \\
        $B_e$ & $64$ & Number of event channels per FIFO time; the complete event input has $KB_e=192$ channels. \\
        $I_{\mathrm{gt}}$ & $\mathbb{R}^{3\times H\times W}$ & Normally exposed reference image at the newest time $i$. \\
        $I_{\mathrm{pred}}$ & $\mathbb{R}^{3\times H\times W}$ & Image reconstructed by MambaSEE. \\
        $p$ & Scalar & Oracle target-brightness prompt, equal to the global mean of $I_{\mathrm{gt}}$. \\
        $f_{\mathrm{see}}$ & Mapping & Complete MambaSEE function from the FIFO observations and $p$ to $I_{\mathrm{pred}}$. \\
        $c,x,y$ & Indices & $c$ indexes RGB channels; $x,y$ are zero-based column and row indices, respectively. \\
        $[\cdot,\cdot]$ & Operator & Concatenation along the channel or token-feature dimension. \\
    \end{longtable}

    \begin{longtable}{@{}p{0.16\textwidth}p{0.20\textwidth}p{\dimexpr0.64\textwidth-4\tabcolsep\relax}@{}}
        \caption{Notation for modality embedding and the Mamba Additive Spatial
        Encoder (MASE).}
        \label{tab:appendix_mase_notation}\\
        \toprule
        \textbf{Symbol} & \textbf{Shape / value} & \textbf{Definition} \\
        \midrule
        \endfirsthead
        \multicolumn{3}{c}{Table~\thetable\ (continued)}\\
        \toprule
        \textbf{Symbol} & \textbf{Shape / value} & \textbf{Definition} \\
        \midrule
        \endhead
        \bottomrule
        \endfoot
        $P_0(x,y)$ & $\mathbb{R}^{4}$ per pixel & Row-first coordinate descriptor containing Bayer parity $(y\bmod2,x\bmod2)$ and normalized position $(y/H,x/W)$. \\
        $P$ & $\mathbb{R}^{C\times H\times W}$ & Learned positional embedding shared by the image and event heads. \\
        $f_{\mathrm{i}},f_{\mathrm{e}}$ & Learned mappings & Modality-specific image and event heads, respectively. \\
        $F_{\mathrm{i}}^k,F_{\mathrm{e}}^k$ & $\mathbb{R}^{C\times H\times W}$ & Position-aware image and event features at time $k$. \\
        $\mathcal C_1,\mathcal C_2$ & $3\times3$ convolutions & Fixed-width fusion convolutions before and after the first pair of GSSBs. \\
        $\phi$ & Activation & H-Swish in MASE; the decoder channel mixers use GELU. \\
        $F^k,\widetilde F^k$ & $\mathbb{R}^{C\times H\times W}$ & Additively fused feature and its activated version. \\
        $\mathcal A_{\mathrm{i}},\mathcal A_{\mathrm{e}}$ & GSSB mappings & Parallel GSSBs with independent parameters. Both receive the same fused feature; the subscripts name branches rather than single-modality inputs. \\
        $Z_{\mathrm{i}}^k,Z_{\mathrm{e}}^k$ & $\mathbb{R}^{C\times H\times W}$ & Outputs of the two parallel GSSB branches. \\
        $Z_{\mathrm{ie}}^k$ & $\mathbb{R}^{C\times H\times W}$ & Mid-level additive fusion of the two branch outputs. \\
        $\mathcal A_{\mathrm{ie}}$ & GSSB mapping & Final GSSB applied after mid-level fusion. \\
        $T_k$ & $\mathbb{R}^{C\times H\times W}$ & MASE output passed to the temporal module. \\
        $U$ & $\mathbb{R}^{L\times C}$ & Flattened visual token sequence entering one GSSB. \\
        $L$ & $HW$ & Number of spatial tokens in a frame. \\
        $C$ & $64$ & Shared feature width used by MASE and the decoder. \\
    \end{longtable}

    \begin{longtable}{@{}p{0.16\textwidth}p{0.20\textwidth}p{\dimexpr0.64\textwidth-4\tabcolsep\relax}@{}}
        \caption{Notation inside a Global State-Space Block (GSSB).}
        \label{tab:appendix_gssb_notation}\\
        \toprule
        \textbf{Symbol} & \textbf{Shape / value} & \textbf{Definition} \\
        \midrule
        \endfirsthead
        \multicolumn{3}{c}{Table~\thetable\ (continued)}\\
        \toprule
        \textbf{Symbol} & \textbf{Shape / value} & \textbf{Definition} \\
        \midrule
        \endhead
        \bottomrule
        \endfoot
        $\Psi$ & Learned mapping & GSSB input projection together with its conditional positional gate. \\
        $\rho=\{\rho_l\}_{l=1}^{L}$ & State-prompt sequence & Semantic prompts produced by routing visual tokens to learned semantic tokens. \\
        $\rho_l$ & State-prompt vector & Routing-derived prompt that modulates the state readout at reordered position $l$. \\
        $\pi$ & Permutation & Token order induced by the hard Gumbel-Softmax semantic router. \\
        $\operatorname{Sort}_{\pi}$, $\operatorname{Unsort}_{\pi}$ & Operators & Apply the semantic permutation and restore the original spatial order. \\
        $U_{\pi}$ & $\mathbb{R}^{L\times 2C}$ & Projected tokens arranged in semantic scan order; the internal width is $2C=128$. \\
        $V_{\pi}$ & $\mathbb{R}^{L\times C}$ & Prompted SSM output after normalization and output projection. \\
        $\mathcal W_o$ & Learned projection & Output projection of the selective state-space path. \\
        $\operatorname{LN}$ & Operator & Layer normalization. \\
        $u_l=(U_\pi)_l$ & Token vector & Input token at reordered sequence position $l$. \\
        $h_l$ & State vector & Selective SSM hidden state after processing $u_l$. \\
        $\bar A_l,\bar B_l$ & SSM parameters & Input-dependent discretized state-transition and input projections. \\
        $c_l$ & SSM parameter & Input-dependent readout vector at sequence position $l$; it is unrelated to the RGB-channel index $c$. \\
        $D_{\mathrm{ssm}}$ & SSM parameter & Direct skip coefficient in the state-space readout. \\
        $o_l$ & Token vector & Output token produced by the prompted selective state-space update. \\
        $\operatorname{SSM}(U_\pi;\rho)$ & $\mathbb{R}^{L\times 2C}$ & Ordered output sequence before the projection back to width $C$. \\
        $\mathcal A(U)$ & $\mathbb{R}^{L\times C}$ & Residual GSSB output after inverse permutation. \\
    \end{longtable}

    \begin{longtable}{@{}p{0.16\textwidth}p{0.20\textwidth}p{\dimexpr0.64\textwidth-4\tabcolsep\relax}@{}}
        \caption{Notation for FIFO temporal aggregation and quantization-aware
        training. The ConvGRU hidden states and nonlinearities remain floating
        point; W8A8 applies to the selected temporal convolutions.}
        \label{tab:appendix_temporal_notation}\\
        \toprule
        \textbf{Symbol} & \textbf{Shape / value} & \textbf{Definition} \\
        \midrule
        \endfirsthead
        \multicolumn{3}{c}{Table~\thetable\ (continued)}\\
        \toprule
        \textbf{Symbol} & \textbf{Shape / value} & \textbf{Definition} \\
        \midrule
        \endhead
        \bottomrule
        \endfoot
        $X_k,\widetilde X_k$ & $\mathbb{R}^{C\times\lfloor H/2\rfloor\times\lfloor W/2\rfloor}$ & Pooled spatial feature and backward-conditioned forward input. \\
        $\mathcal P_b$ & $48\!\to\!64$, $1\times1$ & Bias-free W8A8 projection from reverse state to forward input. \\
        $T_k^f,T_k^b$ & Recurrent feature maps & Time-aligned states of the serial reverse-then-forward passes in Eq.~\ref{eq:temporal_recursions}. \\
        $\operatorname{Up}$ & Operator & Bilinear interpolation that restores a recurrent state to $H\times W$. \\
        $\Gamma_k$ & Concatenated feature & Context formed from $T_k$, $\operatorname{Up}(T_k^f)$, and $\operatorname{Up}(T_k^b)$. \\
        $G,D$ & Learned mappings & Temporal modulation-gate and residual-update branches. $D$ here is unrelated to $D_{\mathrm{ssm}}$. \\
        $g_k$ & $\mathbb{R}^{C\times H\times W}$ & Learned modulation gate generated from $\Gamma_k$. \\
        $\Delta_k$ & $\mathbb{R}^{C\times H\times W}$ & Candidate temporal residual generated by the zero-initialized delta branch. \\
        $H_k$ & $\mathbb{R}^{C\times H\times W}$ & Temporally refined feature; only $H_i$ is decoded for the reported output. \\
        $\odot$ & Operator & Element-wise multiplication. \\
        $x$ & Tensor & Floating-point weights or activations presented to fake quantization. \\
        $s$ & Positive scalar/tensor & Quantization scale; per-output-channel for weights and per-tensor for activations. \\
        $q(x;s)$ & Integer-valued tensor & Rounded and clipped signed 8-bit code. \\
        $Q(x;s)$ & Floating-point tensor & Dequantized fake-quantization output used during QAT. \\
        $[-128,127]$ & Integer range & Full signed INT8 range used by the evaluated temporal quantizer. \\
    \end{longtable}

    \begin{longtable}{@{}p{0.16\textwidth}p{0.20\textwidth}p{\dimexpr0.64\textwidth-4\tabcolsep\relax}@{}}
        \caption{Notation for exposure-conditioned reconstruction and the training
        objective.}
        \label{tab:appendix_decoder_notation}\\
        \toprule
        \textbf{Symbol} & \textbf{Shape / value} & \textbf{Definition} \\
        \midrule
        \endfirsthead
        \multicolumn{3}{c}{Table~\thetable\ (continued)}\\
        \toprule
        \textbf{Symbol} & \textbf{Shape / value} & \textbf{Definition} \\
        \midrule
        \endhead
        \bottomrule
        \endfoot
        $B$ & $\mathbb{R}^{C\times H\times W}$ & Exposure embedding generated from the scalar prompt $p$; it is unrelated to the event width $B_e$. \\
        $\mathcal C_{\mathrm{in}}$ & $3\times3$ convolution & Decoder input projection applied to $H_i+B$. \\
        $R_0$ & $\mathbb{R}^{C\times H\times W}$ & Initial decoder feature after input projection. \\
        $R_l,\widetilde R_l$ & $\mathbb{R}^{C\times H\times W}$ & Input to decoder block $l$ and its normalized depthwise-filtered feature. \\
        $\mathcal C_D^l$ & $5\times5$ depthwise convolution & Local spatial operator in decoder block $l$; it is distinct from the temporal branch $D$. \\
        $\mathcal C_{\mathrm{pw},1}^l,\mathcal C_{\mathrm{pw},2}^l$ & $1\times1$ convolutions & Channel expansion and channel restoration in decoder block $l$. \\
        $\operatorname{GN}$ & Operator & Group normalization with one group in the implementation. \\
        $l$ & Block index & Index of a residual decoder block. \\
        $\mathcal L$ & Scalar & Total training objective. \\
        $N$ & $3HW$ & Number of scalar RGB values in one output image. \\
        $\epsilon_n$ & Scalar & Prediction residual at flattened RGB index $n$. \\
        $\delta_d$ & Difference tensor & Difference between prediction and target gradient magnitudes along direction $d$. \\
        $d$ & $x$ or $y$ & Horizontal or vertical finite-difference direction. \\
        $\nabla_d$ & Operator & Image gradient along direction $d$. \\
        $\|\cdot\|_{1,\mathrm{mean}}$ & Scalar operator & Mean absolute value over all elements. \\
    \end{longtable}
\endgroup

\clearpage
\section{Additional Qualitative Results on SEE-600K}

\begin{figure}[!ht]
    \centering
    \setlength{\tabcolsep}{2pt}
    \renewcommand{\arraystretch}{1.0}
    \begin{tabular}{@{}ccc@{}}
        \textbf{Input} & \textbf{MambaSEE} & \textbf{Ground Truth} \\
        \multicolumn{3}{@{}l@{}}{\scriptsize Low-to-normal, indoor
        (scene 018); prediction: 24.69\,dB / 0.883 SSIM} \\
        \includegraphics[width=0.32\textwidth]{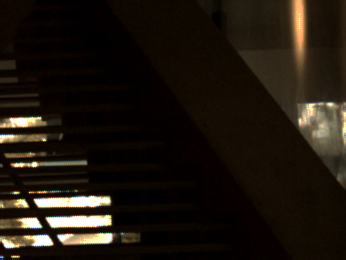} &
        \includegraphics[width=0.32\textwidth]{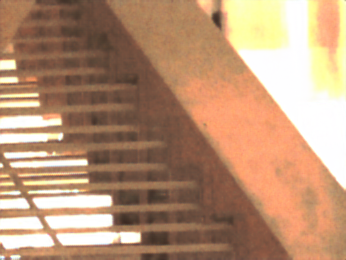} &
        \includegraphics[width=0.32\textwidth]{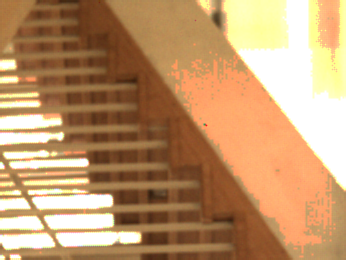} \\
        \multicolumn{3}{@{}l@{}}{\scriptsize Low-to-normal, outdoor
        (scene 200); prediction: 28.30\,dB / 0.922 SSIM} \\
        \includegraphics[width=0.32\textwidth]{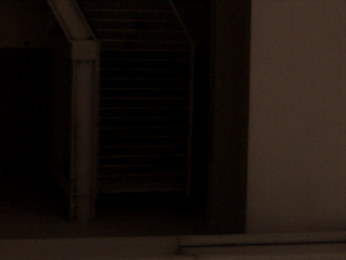} &
        \includegraphics[width=0.32\textwidth]{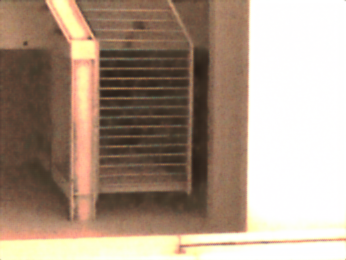} &
        \includegraphics[width=0.32\textwidth]{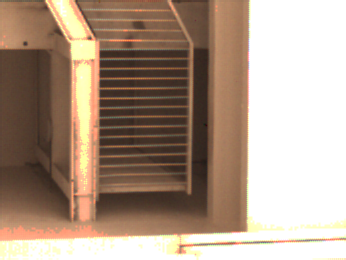} \\
        \multicolumn{3}{@{}l@{}}{\scriptsize High-to-normal, indoor
        (scene 065); prediction: 29.58\,dB / 0.922 SSIM} \\
        \includegraphics[width=0.32\textwidth]{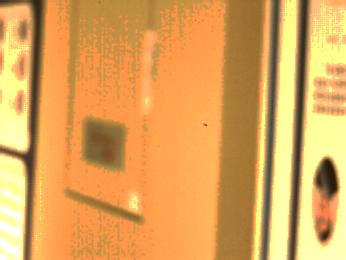} &
        \includegraphics[width=0.32\textwidth]{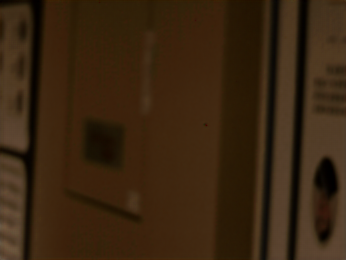} &
        \includegraphics[width=0.32\textwidth]{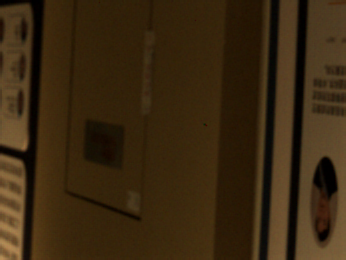} \\
        \multicolumn{3}{@{}l@{}}{\scriptsize High-to-normal, outdoor
        (scene 136); prediction: 31.76\,dB / 0.910 SSIM} \\
        \includegraphics[width=0.32\textwidth]{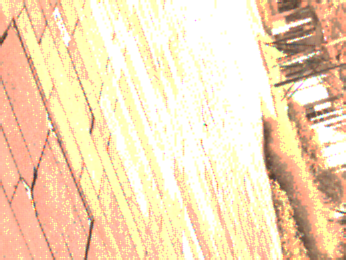} &
        \includegraphics[width=0.32\textwidth]{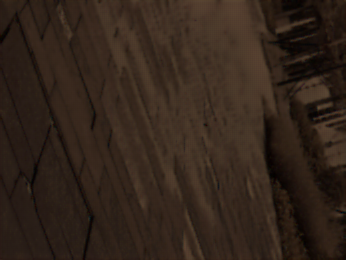} &
        \includegraphics[width=0.32\textwidth]{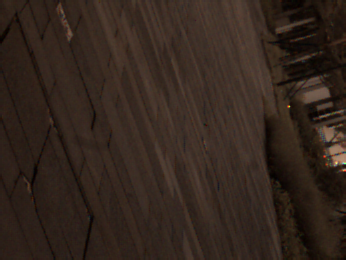}
    \end{tabular}
    \caption{\small Additional qualitative results on SEE-600K. Each row
    shows the input, MambaSEE prediction, and normally exposed ground truth.
    The rows cover low-to-normal indoor, low-to-normal outdoor,
    high-to-normal indoor, and high-to-normal outdoor cases, respectively.
    Prediction PSNR/SSIM values are given in the row labels.}
    \label{fig:appendix_see_qualitative}
\end{figure}

\begin{figure}[!ht]
    \centering
    \setlength{\tabcolsep}{2pt}
    \renewcommand{\arraystretch}{1.0}
    \begin{tabular}{@{}ccc@{}}
        \textbf{Input} & \textbf{MambaSEE} & \textbf{Ground Truth} \\
        \multicolumn{3}{@{}l@{}}{\scriptsize Low-to-normal, indoor
        (scene 075); prediction: 27.96\,dB / 0.868 SSIM} \\
        \includegraphics[width=0.32\textwidth]{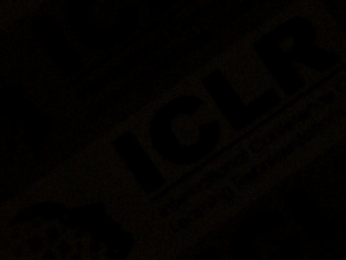} &
        \includegraphics[width=0.32\textwidth]{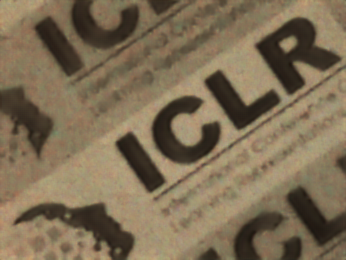} &
        \includegraphics[width=0.32\textwidth]{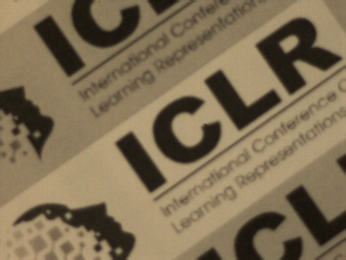} \\
        \multicolumn{3}{@{}l@{}}{\scriptsize Low-to-normal, indoor
        (scene 074); prediction: 25.94\,dB / 0.787 SSIM} \\
        \includegraphics[width=0.32\textwidth]{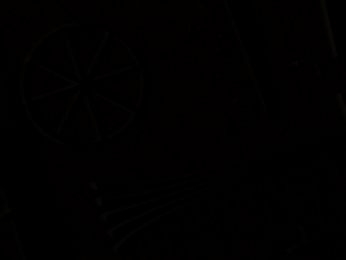} &
        \includegraphics[width=0.32\textwidth]{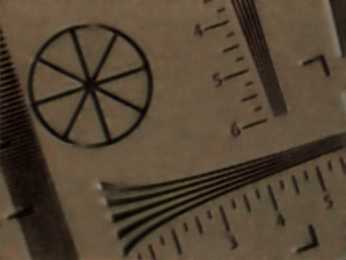} &
        \includegraphics[width=0.32\textwidth]{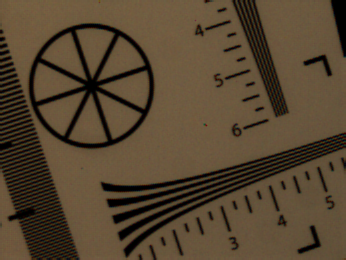} \\
        \multicolumn{3}{@{}l@{}}{\scriptsize Low-to-normal, outdoor
        (scene 225); prediction: 22.57\,dB / 0.788 SSIM} \\
        \includegraphics[width=0.32\textwidth]{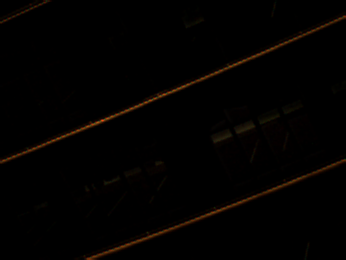} &
        \includegraphics[width=0.32\textwidth]{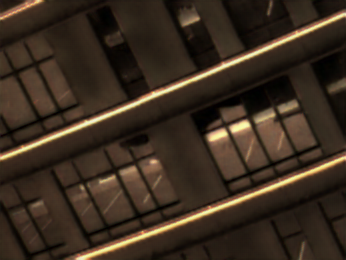} &
        \includegraphics[width=0.32\textwidth]{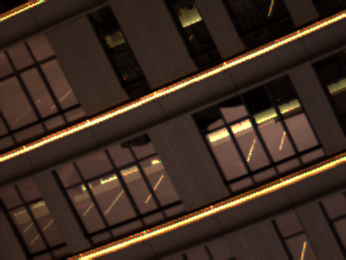} \\
        \multicolumn{3}{@{}l@{}}{\scriptsize High-to-normal, outdoor
        (scene 112); prediction: 31.11\,dB / 0.869 SSIM} \\
        \includegraphics[width=0.32\textwidth]{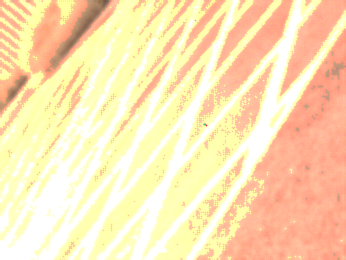} &
        \includegraphics[width=0.32\textwidth]{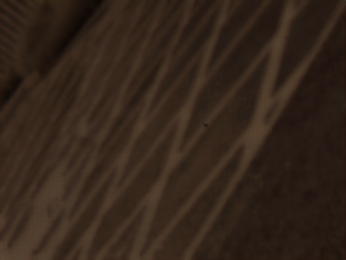} &
        \includegraphics[width=0.32\textwidth]{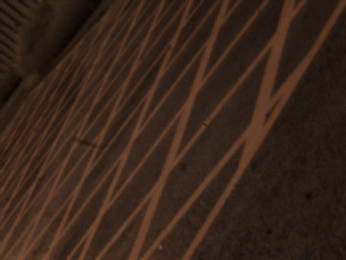}
    \end{tabular}
    \caption{\small Further qualitative results from four additional
    SEE-600K test scenes. The examples emphasize recovery of printed text,
    resolution patterns, nighttime outdoor structures, and repetitive
    geometry. The layout follows
    Fig.~\ref{fig:appendix_see_qualitative}; all eight displayed examples are
    drawn from different test scenes.}
    \label{fig:appendix_see_qualitative_more}
\end{figure}

Figures~\ref{fig:appendix_see_qualitative} and
\ref{fig:appendix_see_qualitative_more} complement the direct method
comparison in the main paper with scene-diverse results on challenging
SEE-600K inputs. The eight examples come from different test scenes and span
low-to-normal and high-to-normal correction in indoor and outdoor
environments. They also cover varied content, including fine text, resolution
patterns, nighttime structures, and repetitive geometry. Normal-exposure
target reconstruction for normal-light inputs is evaluated quantitatively in
the main paper.

\clearpage

For severely underexposed inputs, MambaSEE recovers the principal scene
layout and structural boundaries from observations in which little content is
directly visible. For overexposed inputs, it suppresses saturation and moves
the global brightness and surface appearance toward the normal-light
reference. The results illustrate that the same compact model handles two
opposite exposure corrections across indoor and outdoor scenes without
post-processing. Remaining differences are mainly local smoothing and small
color deviations in strongly saturated or texture-rich regions.

\end{document}